\documentclass[10pt,twocolumn,letterpaper]{article}

\usepackage[pagenumbers]{cvpr}

\usepackage{makecell}
\usepackage{multirow}
\usepackage{colortbl}
\usepackage{microtype}
\usepackage[above]{placeins}
\definecolor{defaultbg}{RGB}{222,235,247}
\usepackage{mathtools}
\usepackage[dvipsnames]{xcolor}
\newcommand{\std}[1]{{\scriptsize$\,\pm\,$#1}}

\newcommand{\nameMethod}{\mbox{MemoWrist}\xspace}

\AtEndPreamble{%
  \crefname{table}{Tab.}{Tabs.}
  \Crefname{table}{Tab.}{Tabs.}
  \crefname{figure}{Fig.}{Figs.}
  \Crefname{figure}{Fig.}{Figs.}
  \crefname{subfigure}{Fig.}{Figs.}
  \Crefname{subfigure}{Fig.}{Figs.}
  \crefname{section}{Sec.}{Secs.}
  \Crefname{section}{Sec.}{Secs.}
  \crefname{subsection}{Sec.}{Secs.}
  \Crefname{subsection}{Sec.}{Secs.}
  \crefname{subsubsection}{Sec.}{Secs.}
  \Crefname{subsubsection}{Sec.}{Secs.}
}

\DeclareCaptionFont{compactlines}{\looseness=-1\relax}
\AtBeginDocument{%
  \setlength{\abovedisplayskip}{4pt plus 2pt minus 1pt}%
  \setlength{\belowdisplayskip}{4pt plus 2pt minus 1pt}%
  \setlength{\abovedisplayshortskip}{0pt plus 2pt}%
  \setlength{\belowdisplayshortskip}{4pt plus 2pt minus 1pt}%
}

\makeatletter
\renewcommand\paragraph{\@startsection{paragraph}{4}{\z@}%
                {1ex plus 0.2ex minus 0.1ex}%
                {-1.0em}%
                {\reset@font\normalsize\bfseries}}
\makeatother

\makeatletter
\@clubpenalty=\clubpenalty
\newcommand{\paperpagebreak}{%
  \par\newpage
  \if@firstcolumn\else\null\newpage\fi
}
\makeatother

\definecolor{cvprblue}{rgb}{0.21,0.49,0.74}
\usepackage[pagebackref,breaklinks,colorlinks,allcolors=cvprblue]{hyperref}

\title{MemoWrist: Spatial Memory for Real-Time Robot Manipulation\\
with a Single Wrist Camera}
\author{
~~~~~~~~~~~Hsuan-I Ho$^{1}$
\and
Can Zhang$^{2}$
\and
Yu-Chiang Frank Wang$^{1}$
\and
GimHee Lee$^{2}$ ~~~~~~~~~~~~~~~~
\and
\\
~~~~~~~~~~~~~~~~~$^{1}$NVIDIA ~~~~~~~~~~~~~~~~~ $^{2}$NUS ~~~~~~~~~~~~~~~~~
\and
\\
\makebox[0.9\textwidth]{\url{https://memowrist.github.io}}
}

\begin{document}
\twocolumn[{%
\renewcommand\twocolumn[1][]{#1}%
\maketitle
\begingroup
    \centering
    \captionsetup{type=figure}
    \includegraphics[width=\textwidth]{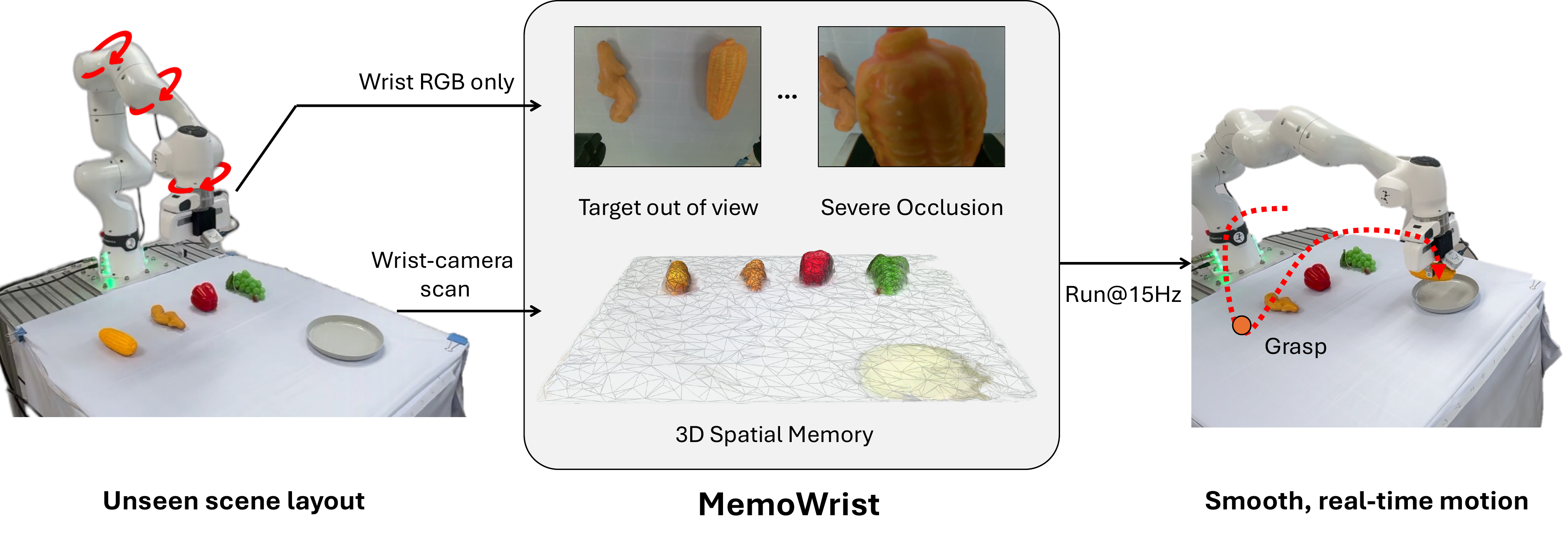}
    \caption{\textbf{\nameMethod} is a fine-tuning and deployment framework that eliminates external camera setups and enables real-time manipulation with a single wrist camera.
    Given an unseen test layout, the 3D spatial memory is built from a wrist-camera scan before execution (left).
    During execution, the wrist camera only sees part of the scene and is often occluded (middle), while the spatial memory keeps the full scene available to the policy, producing smooth, real-time trajectories (right).
    }
    \label{fig:teaser}
    \par\vspace{6pt}
\endgroup%
}]
\begingroup
\begin{abstract}
Most vision-language-action (VLA) policies rely on external cameras for broad scene coverage, which assumes a fixed setup and limits deployment in unfamiliar and unstructured environments.
While a single wrist camera removes this infrastructure requirement, its narrow field of view and frequent occlusions leave the policy without sufficient context to plan beyond the current view.
We introduce \nameMethod, a fine-tuning and deployment framework based on the insight that scene context can persist in spatial memory even when it disappears from view. 
From a short wrist-camera scan before execution, \nameMethod constructs a 3D spatial memory that complements live wrist observations and supports action planning beyond the visible region.
The memory serves as a plug-and-play input across VLA backbones, with only a single wrist camera required during fine-tuning and inference.
We evaluate the robustness of \nameMethod to environment changes and its longer-horizon manipulation capability on two newly created benchmarks with randomized layouts.
\nameMethod matches policies equipped with external cameras in unchanged environments, is more robust when the environment changes, and surpasses them on longer-horizon tasks, while consistently outperforming wrist-only and frame-memory VLA baselines.
In real-robot experiments, \nameMethod runs in real time and achieves a higher success rate than the wrist-only baseline (93.3\% vs.\ 56.7\%) on 30 unseen test layouts.
We further demonstrate zero-shot integration with an off-the-shelf LLM agent, which plans from the same spatial memory for execution by our policy in an unseen environment at a low API cost.
\end{abstract}

\section{Introduction}
\label{sec:intro}

Recent success in large-scale vision pretraining and spatial grounding has enabled the development of a range of robot foundation models~\cite{black2025pi05,yuan2026qwenrobotmanip,kim2026cosmospolicy,ye2026dreamzero}.
Among these, vision-language-action (VLA) models translate pretrained visual and language knowledge into robot actions by learning from diverse demonstrations~\cite{collaboration2024openx,khazatsky2024droid,internmanip2025}.
However, real-world deployment often requires scene-specific fine-tuning for the target robot and camera setup.
This setup typically combines a wrist camera for local observations with fixed external cameras that provide a global view of the workspace.
For policies fine-tuned with this setup, a different camera configuration at inference can lead to degraded performance~\cite{fei2026liberoplus}.
As a result, this dependence on a fixed camera configuration limits deployment \mbox{flexibility across environments}.

Learning a policy with a single wrist camera reduces this dependence on external infrastructure~\cite{chi2024umi}, but leaves the policy with a limited view that moves with the gripper.
For instance, during pick-and-place, this view may contain only part of the target while the destination lies outside the field of view.
Grasping the target can further block the camera's view, as shown by the corn in \cref{fig:teaser}.
To place the grasped object, the policy must recall the destination's location from earlier observations.
Longer-horizon tasks further extend this requirement to other objects that the robot must revisit after they leave the wrist view.
While frame or feature memory can retain these earlier observations~\cite{shi2026memoryvla,dai2026robomme}, such visual information changes drastically as the robot moves.
Thus, simply storing past wrist views as memory does not explicitly provide the robot with 3D spatial information.

To address this limitation, we introduce \textbf{\nameMethod}, a new fine-tuning framework to learn robust wrist-only VLA policies with persistent 3D spatial memory (\cref{fig:teaser}).
The key idea is to use known hand-eye calibration and end-effector poses from robot proprioception to reconstruct a metric 3D scene in robot-base coordinates, which keeps observed object locations consistent across wrist viewpoints.
Before each task, the robot follows a predefined scan trajectory and fuses its wrist RGB-D observations into a textured mesh as it moves.
The resulting mesh serves as persistent spatial memory, which we render as a bird's-eye-view (BEV) image to provide global scene context beyond the current wrist view.
The same mesh can also supply 3D pointmaps to backbones that require geometric inputs.
The memory can therefore serve as a plug-in for VLA backbones that accept RGB images or other 3D representations through their existing inputs.
We demonstrate this versatility in real-world deployments with two backbones, RGB-based $\pi_{0.5}$~\cite{black2025pi05} and 3D geometry-aware PointmapVLA~\cite{hwang2026pointmapvla}.

To assess the generalization of wrist-only policies, we create a fine-tuning and evaluation dataset with 1,164 demonstrations and 353k training frames across three complementary tasks (\cref{fig:tasks}).
We observe that standard LIBERO~\cite{liu2023libero} has largely saturated under nearly fixed object positions, limiting its value for evaluating generalization to new scene layouts (supplementary~\cref{sec:supp_libero_layouts}).
We therefore introduce \textbf{LIBERO-RAND}, with 500 demonstrations covering randomized target, basket, and distractor positions.
Its evaluation includes challenging layouts with widely separated targets and baskets, as well as changes in floor height and cameras.
To extend this evaluation to longer task sequences, we design \textbf{Glyph}, with 500 demonstrations of ordered digit-tile manipulation under randomized layouts.
These simulation tasks alone cannot establish whether a policy transfers to physical execution.
We therefore collect \textbf{VegiReal2Sim}, with 164 real-world manipulation episodes reconstructed in 4D, and build digital replicas of the recorded scenes in simulation.
We design 30 test layouts to evaluate transfer in both directions and conduct a total of 150 real-robot trials across five policy configurations.

\begin{figure}[t]
\centering
\includegraphics[width=\linewidth]{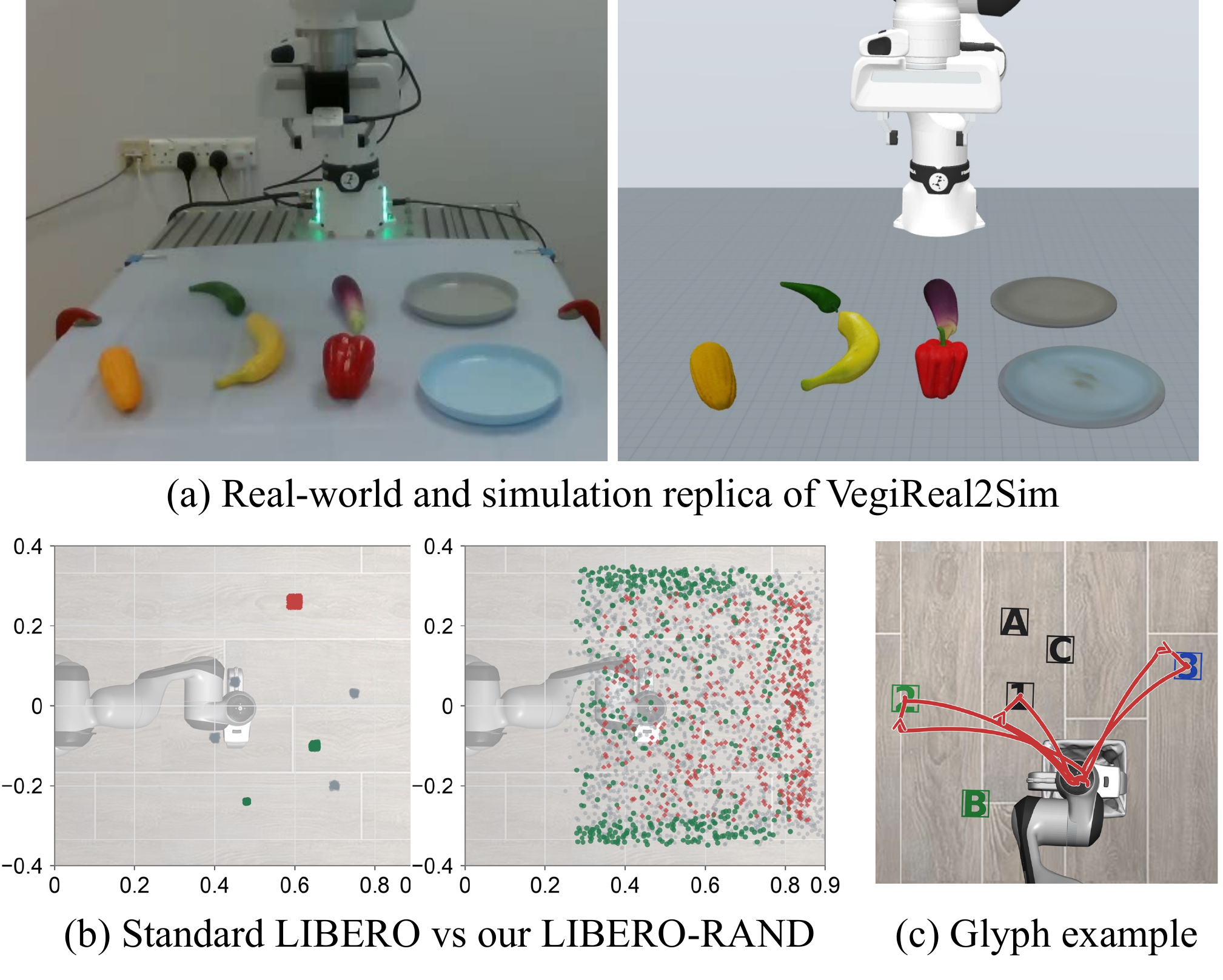}
\caption{\textbf{New tasks and datasets.}
(a) \textbf{VegiReal2Sim} real capture and simulation replica with matched viewpoints and object layout.
(b) Object position distributions in standard LIBERO (left) and \textbf{LIBERO-RAND} (right), showing~\textcolor{OliveGreen}{targets},~\textcolor{Bittersweet}{basket}, and~\textcolor{gray}{distractors}.
(c) \textbf{Glyph} training demonstration for placing tiles $1 \rightarrow 2 \rightarrow 3$ into the basket, with the recorded~\textcolor{red}{trajectory}.}
\label{fig:tasks}
\end{figure}

Experiments show that \nameMethod consistently outperforms wrist-only and frame-memory baselines, while achieving performance comparable to or better than policies using an external camera.
The benefits extend to longer task sequences and real-robot deployment, with transfer between real and simulated environments.
We further demonstrate zero-shot manipulation in an unseen simulated scene by connecting our wrist-only policy to a multimodal LLM agent.
In summary, our contributions are:
\begin{itemize}
    \item A wrist-only VLA framework that reconstructs 3D spatial memory to provide global scene context to RGB-based and geometry-aware policies.
    \item New tasks and datasets for fine-tuning wrist-only policies and testing layout robustness, multi-step manipulation, and real/simulation transfer.
    \item Demonstrations of scene generalization and transfer across real and simulated environments, with an application in zero-shot multimodal LLM manipulation.
\end{itemize}

\begin{figure*}[t]
\centering
\includegraphics[width=\textwidth]{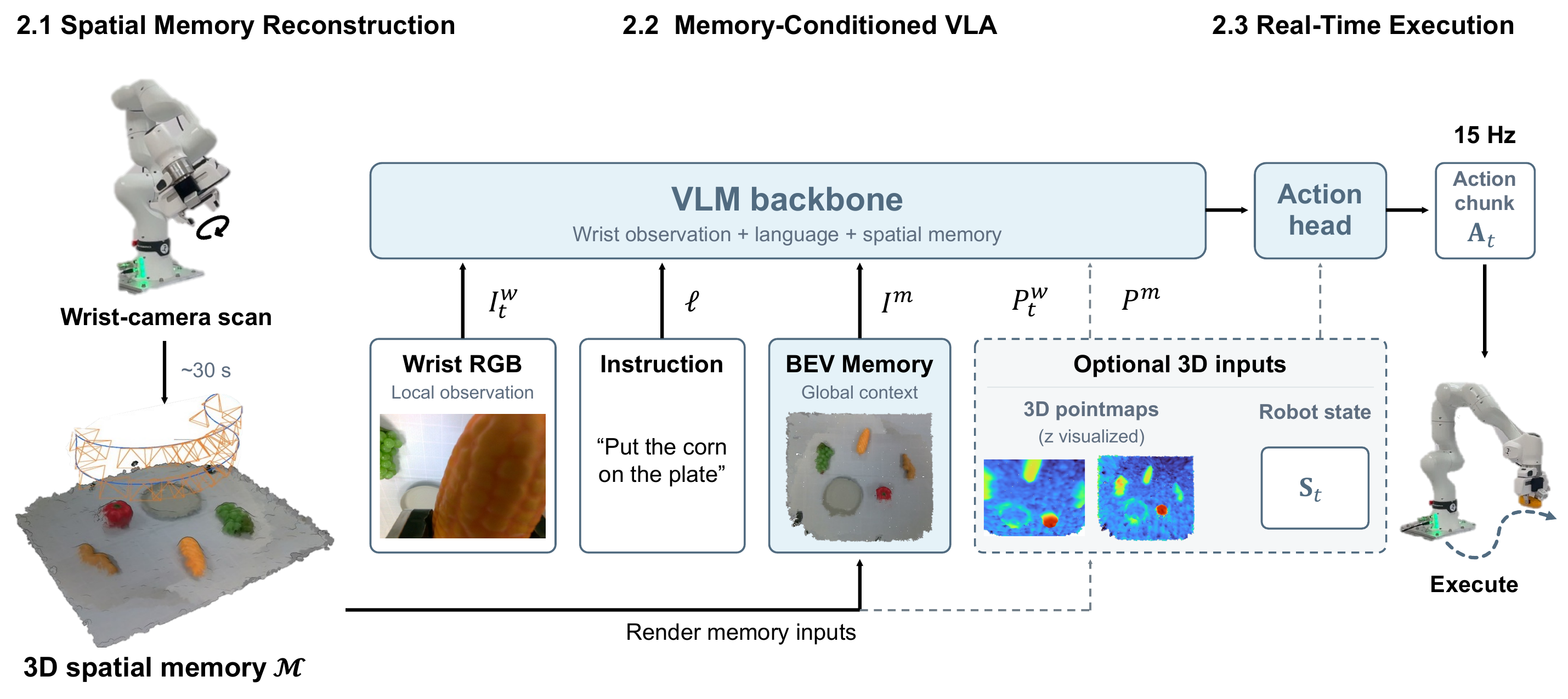}
\caption{\textbf{Overview of \nameMethod.}
A wrist-camera scan reconstructs a 3D spatial memory $\mathcal M$ along a scan trajectory (\cref{sec:reconstruction}). The VLM backbone combines the current wrist RGB $I^w_t$, language instruction $\ell$, and BEV memory image $I^m$ to condition the action head.
Geometry-aware backbones additionally receive wrist and memory pointmaps $P^w_t,P^m$ and robot state $\mathbf S_t$ (\cref{sec:memory_vla}).
Action chunks $\mathbf A_t$ are predicted in real time and executed through 15\,Hz robot commands (\cref{sec:deployment}).}
\label{fig:framework}
\end{figure*}

\section{Method}
\label{sec:method}

\Cref{fig:framework} provides an overview of \nameMethod.
Given a calibrated robot-camera system, we aim to learn a \emph{real-time} manipulation policy that generalizes across scene layouts using a \emph{single wrist RGB-D camera} during fine-tuning and inference. We detail each component below.

\subsection{3D Spatial Memory Reconstruction}
\label{sec:reconstruction}

To provide a wrist-only policy with persistent 3D spatial memory, we reconstruct the workspace in robot-base coordinates.
The key idea is to use hand-eye calibration and proprioception to align incoming RGB-D observations in this shared coordinate system and fuse them as the arm moves above the workspace.

Let $K_w$ denote the camera intrinsics, $T_b(t)$ the base-to-end-effector transform obtained from proprioception at time $t$, and $T_e$ the calibrated end-effector-to-camera transform.
Their composition gives the base-to-camera transform $T_w(t)=T_eT_b(t)=[R_w(t)\mid\mathbf t_w(t)]$, with rotation $R_w(t)$ and translation $\mathbf t_w(t)$.
This transform projects a query point $\mathbf q$ from robot-base coordinates into the wrist image as
\begin{equation}
    z_q[u_q,v_q,1]^\top=K_w\bigl(R_w(t)\mathbf q+\mathbf t_w(t)\bigr),
    \label{eq:voxel_projection}
\end{equation}
where $\mathbf u_q=(u_q,v_q)$ is its pixel location and $z_q$ is its depth in camera coordinates.
For an RGB-D observation $(I_t,D_t)$ at time $t$, each observed surface point $\mathbf q$ satisfies $z_q=D_t(\mathbf u_q)$ and has color $I_t(\mathbf u_q)$.

Following nvblox~\cite{millane2024nvblox}, we represent the workspace volume as a 3D voxel grid storing a truncated signed distance field (TSDF)~\cite{newcombe2011kinectfusion,oleynikova2017voxblox}.
For each voxel center $\mathbf q$, \cref{eq:voxel_projection} gives its pixel location $\mathbf u_q$ and camera depth $z_q$.
We query the surface depth $d_t=D_t(\mathbf u_q)$ at this pixel and compute the signed-distance observation as
\begin{equation}
    s_t(\mathbf q)=d_t-z_q.
    \label{eq:tsdf_observation}
\end{equation}
During the wrist-camera scan, we update each voxel's TSDF with a moving average of these observations weighted by the inverse square of $z_q$, then truncate the result.
This gives closer wrist views greater weight and reduces the influence of noise in more distant \mbox{depth measurements}.

To improve viewpoint coverage for better reconstruction quality, we design the scan trajectory to move the wrist camera around the workspace while keeping it aimed at the manipulation region (see \cref{fig:framework}, left).
After the scan, we extract the TSDF's zero level set as a triangle mesh using marching cubes.
The resulting colored mesh $\mathcal{M}$ serves as fixed spatial memory during execution.
The full scan and memory building process takes approximately 30--40\,s.

\subsection{Memory-Conditioned VLA}
\label{sec:memory_vla}
Existing VLA policies commonly pair wrist observations with an external view of the workspace to predict actions~\cite{black2025pi05,hwang2026pointmapvla}.
Their VLM backbone encodes these RGB views $I^w_t$ and $I^e_t$ with an instruction $\ell$ to condition an action head,
\begin{equation}
    \begin{gathered}
        (I^w_t,I^e_t,\ell;\cdot)\xmapsto{\mathrm{VLM}}(\mathbf K_t,\mathbf V_t),\\
        \mathbf A_t^{\tau+\delta}=\mathbf A_t^\tau+\delta\,v_\theta(\mathbf A_t^\tau,\tau,\mathbf K_t,\mathbf V_t;\cdot).
    \end{gathered}
    \label{eq:policy_inputs}
\end{equation}
The action head predicts an action chunk $\mathbf A_t$ through iterative denoising with flow matching.

However, this formulation conditions each action chunk on the current observations and provides no persistent scene memory.
For wrist-only deployment, removing the external view therefore leaves the policy without information about objects outside the wrist field of view.
Without global context to guide motion toward these objects, the policy can become stuck in local motions that do not advance the task.
To address this limitation, we render a bird's-eye-view (BEV) memory image $I^m$ from our 3D mesh and use it to replace $I^e_t$ in~\cref{eq:policy_inputs} (see~\cref{fig:framework} middle).
By showing the scanned workspace in one view, this BEV memory supplies persistent global context for planning, while live wrist RGB guides close-range object manipulation.
Our viewpoint ablation supports this BEV choice (\cref{tab:ablation}). During fine-tuning, we update the policy with its original flow-matching loss,
\begin{equation}
        \mathcal L_{\mathrm{FM}}=\mathbb E_{\mathbf A_t,\epsilon,\tau}\bigl[
        \big\|v_\theta(\mathbf A_t^\tau,\tau\mid I^w_t,\textcolor{red}{I^m},\ell;\cdot)
        -(\mathbf A_t-\epsilon)\big\|_2^2\bigr].
    \label{eq:flow_matching_loss}
\end{equation}

Beyond the BEV memory image, the same 3D mesh also supports geometry-aware VLAs that require pointmaps.
We obtain these inputs by rendering the mesh from the BEV and current wrist viewpoints,
\begin{equation}
    \begin{aligned}
        \text{BEV memory:}\quad \mathcal M &\xmapsto{\mathcal R(\Pi_{\mathrm{BEV}})} (I^m,P^m),\\
        \text{Wrist pointmap:}\quad \mathcal M &\xmapsto{\mathcal R(\Pi_w(t))} P^w_t.
    \end{aligned}
    \label{eq:memory_render}
\end{equation}
Here $\mathcal R$ denotes the mesh rasterizer given the camera projection $\Pi$.
The resulting pointmaps $P$ store robot-base XYZ per valid pixel and supply the geometric inputs in~\cref{eq:policy_inputs} through the backbone's existing input paths.

\begin{table}[t]
\centering
\caption{\textbf{Inference time and execution rate on the FR3 and RTX 4090.} Inference cost per action is inference time divided by the number of actions sent. Execution rate is 1000 divided by the mean interval (ms) between consecutive command timestamps across runs.}
\label{tab:runtime}
\small
\setlength{\tabcolsep}{2pt}
\begin{tabular*}{\columnwidth}{@{\extracolsep{\fill}}lrr@{}}
\toprule
Measurement & $\pi_{0.5}$~\cite{black2025pi05} & PointmapVLA~\cite{hwang2026pointmapvla} \\
\midrule
Sent / predicted actions per chunk & 8 / 16 & 6 / 8 \\
Inference time per chunk (ms) & 127 & 330 \\
Inference cost per action (ms) & 16 & 55 \\
\midrule
\textbf{Measured execution rate} & \textbf{14.6\,Hz} & \textbf{14.8\,Hz} \\
\bottomrule
\end{tabular*}
\end{table}

\begin{table*}[t]
\centering
\caption{\textbf{Results on LIBERO-RAND.} We report success rate (\%) over 5 seeds. Unchanged uses a 0\,cm floor-height change and the original camera view.
The $\pm$8\,cm result averages the $-$8 and $+$8\,cm rates within each seed. 
\textbf{Bold} and \underline{underlined} indicate the best and the second best results in each column. Policies without an external camera retain their Unchanged result at 45$^\circ$.}
\label{tab:libero500}
\small
\setlength{\tabcolsep}{4pt}
\begin{tabular}{@{}llccccc@{}}
 & & \multicolumn{2}{c}{Same Env.} & \multicolumn{3}{c}{Environment Changes} \\
\cmidrule(lr){3-4}\cmidrule(l){5-7}
Input & Method & Easy & Hard & Unchanged & \makecell{Floor height\\$\pm$8\,cm} & \makecell{Ext.\ camera\\45$^\circ$} \\
\midrule
\multirow{2}{*}{Wrist + Ext.} & $\pi_{0.5}$~\cite{black2025pi05} & 88.4\std{5.9} & \underline{73.6}\std{8.8} & \underline{89.6}\std{1.7} & 71.0\std{2.5} & 36.0\std{4.2} \\
 & PointmapVLA~\cite{hwang2026pointmapvla} (w/ GT pointmaps) & \textbf{97.2}\std{2.3} & 70.0\std{4.2} & \underline{89.6}\std{1.7} & 83.0\std{3.4} & 88.0\std{3.5} \\
\midrule
\midrule
\multirow{2}{*}{Wrist} & $\pi_{0.5}$~\cite{black2025pi05} & 58.0\std{1.4} & 6.8\std{3.9} & 57.2\std{6.3} & 50.6\std{3.2} & 57.2\std{6.3} \\
 & PointmapVLA~\cite{hwang2026pointmapvla} (w/ GT pointmaps) & 49.6\std{4.3} & 13.6\std{3.3} & 52.4\std{4.3} & 49.6\std{3.4} & 52.4\std{4.3} \\
\midrule
\multirow{6}{*}{Wrist + Memory} & MemoryVLA~\cite{shi2026memoryvla} (OpenVLA) & 49.2\std{3.6} & 5.6\std{0.9} & 34.8\std{4.1} & 28.4\std{3.3} & 34.8\std{4.1} \\
 & MME-VLA FrameSamp+Modul~\cite{dai2026robomme} ($\pi_{0.5}$) & 39.2\std{9.7} & 4.8\std{3.0} & 40.4\std{6.1} & 32.4\std{5.7} & 40.4\std{6.1} \\
 & NativeMEM~\cite{wang2026nativemem} ($\pi_{0.5}$) & 49.6\std{11.2} & 11.2\std{3.0} & 56.4\std{11.8} & 38.4\std{5.2} & 56.4\std{11.8} \\
 & SimpleMemVLA~\cite{yin2026simplememvla} (Qwen3.5-4B) & 74.0\std{4.7} & 15.6\std{2.2} & 71.2\std{11.9} & 28.0\std{2.3} & 71.2\std{11.9} \\
 & Ours ($\pi_{0.5}$) & 92.0\std{2.4} & 70.4\std{6.2} & 88.4\std{3.6} & \underline{85.0}\std{2.1} & \underline{88.4}\std{3.6} \\
 & Ours (PointmapVLA) & \underline{96.8}\std{1.1} & \textbf{85.2}\std{3.0} & \textbf{97.2}\std{1.1} & \textbf{86.2}\std{2.6} & \textbf{97.2}\std{1.1} \\
\bottomrule
\end{tabular}
\end{table*}

\begin{figure*}[t]
\centering
\includegraphics[width=\textwidth]{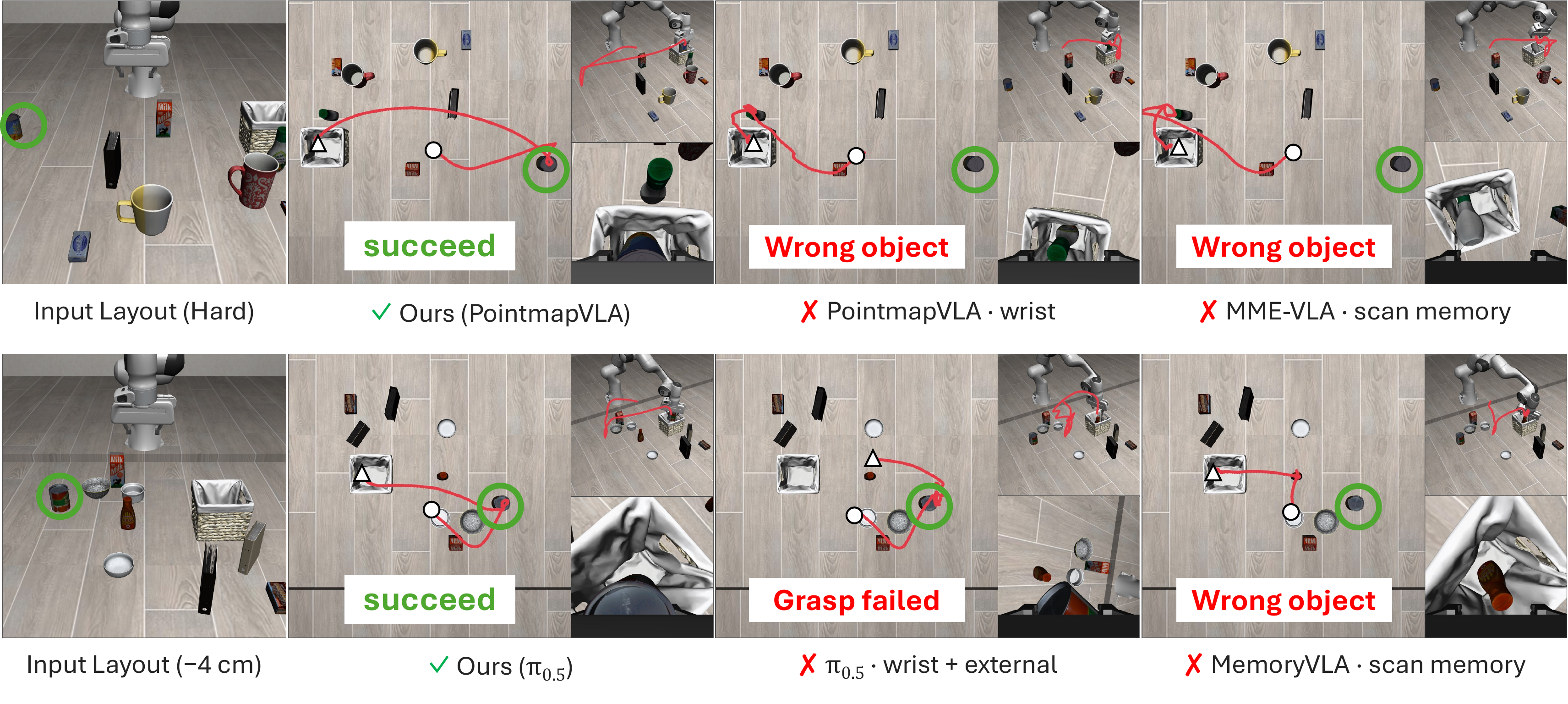}
\vspace{-2em}
\caption{\textbf{Qualitative results on LIBERO-RAND.}
Our test benchmark contains fully randomized and unseen layouts, including a Hard layout with separated objects (top) and a layout with the floor lowered by 4cm (bottom).
MME-VLA and MemoryVLA receive the frames from the wrist-camera scan pinned in their memory.
\textcolor{ForestGreen}{Green circles} mark the targets; $\bigcirc$ and $\triangle$ mark the start and end of the episode.}
\label{fig:libero500_results}
\end{figure*}

\subsection{Real-Time Execution}
\label{sec:deployment}

We collect real-robot demonstrations and 3D spatial memory from wrist camera scans through Meta Quest teleoperation, then fine-tune $\pi_{0.5}$ and PointmapVLA as RGB-based and geometry-aware variants.
Our deployment uses a Franka FR3 with a wrist-mounted RealSense D405 and an RTX 4090 GPU.
During inference, the BEV memory image $I^m$ and memory pointmap $P^m$ remain fixed, while we render the wrist pointmap $P^w_t$ from the current wrist-camera pose.

\Cref{tab:runtime} summarizes inference time per chunk and inference cost per action.
While our policies are trained on continuous demonstrations, waiting for inference between action chunks introduces pauses during robot execution~\cite{chi2024umi,black2025rtc}.
These pauses become more obvious for PointmapVLA, which has a shorter action chunk and longer inference time.
To reduce these pauses, we implement a time-aligned execution controller that overlaps inference with robot motion at a 15\,Hz command rate and anchors each chunk to its observation time.
We measure execution rates of 14.6\,Hz for $\pi_{0.5}$ and 14.8\,Hz for PointmapVLA.
Supplementary~\cref{sec:supp_execution} provides the execution timeline and further details.

\section{Tasks and Datasets}
\label{sec:tasks}

Complementing our proposed wrist-only policy, we design new tasks and datasets for experiments under randomized scene layouts, changes in the deployment environment, and longer task sequences.
\Cref{fig:tasks} provides an overview of the tasks and datasets.

\paragraph{LIBERO-RAND.}
In standard LIBERO~\cite{liu2023libero}, the Object test set uses narrowly varied layouts, and our wrist baselines already exceed 98\% success.
Success on these recurring arrangements provides limited evidence of generalization when task objects fall outside the wrist view (\cref{sec:supp_libero_layouts}).
We therefore construct LIBERO-RAND by randomizing the target, basket, and distractor positions, together with the number and identities of distractors.
After setting up the layout, we generate demonstrations by adapting human-recorded pickup and placement segments with MimicGen~\cite{mandlekar2023mimicgen} and connecting them with cuRobo~\cite{sundaralingam2023curobo} motion planning.
We retain layouts with successful demonstrations that pass grasp, contact, and independent replay checks in simulation.
The resulting dataset contains 500 training episodes with 82,411 frames, 50 Easy layouts, 50 Hard layouts, and 50 layouts for robustness evaluation.
We use this dataset for benchmarking, baseline comparisons (\cref{sec:exp_libero500}), and ablations (\cref{sec:exp_ablation}).

\paragraph{Glyph.}
We design Glyph to test whether spatial memory supports longer manipulation sequences when the next target is outside the wrist view.
The scene contains the digits 1, 2, and 3 alongside letter distractors, and the robot must place one to three requested digit tiles into a basket in the instructed order.
Following LIBERO-RAND, we randomize the tile and basket positions and adapt pickup and placement demonstrations to the sampled layouts.
The resulting dataset contains 500 training episodes with 219,431 frames, 50 Easy layouts, and 50 Hard layouts.
We evaluate each split by sequence length, counting an episode as successful only when all requested tiles are deposited in the correct order.
This dataset is mainly used for baseline \mbox{comparisons (\cref{sec:exp_glyph})}.

\paragraph{VegiReal2Sim.}
To evaluate real-world manipulation and transfer between domains, we collect VegiReal2Sim with a Franka FR3 robot teleoperated through Meta Quest.
Each demonstration begins with a wrist-camera scan following the same trajectory used at deployment.
We then record synchronized RGB-D videos from a wrist-mounted RealSense D405 and three external D435 cameras, together with robot states and language instructions for placing food objects on plates.
We use these multi-view recordings to build a 4D replica of each episode, preserving its task instruction, object positions, and robot trajectory.
The paired real/simulation dataset contains 164 demos with 12 instructions and 51,481 training frames at 15\,Hz.
This paired data is used for real-robot evaluation and transfer in both directions (\cref{sec:exp_closedloop}).

\section{Experiments}
\label{sec:exp}

\begin{figure*}[t]
\centering
\includegraphics[width=\textwidth]{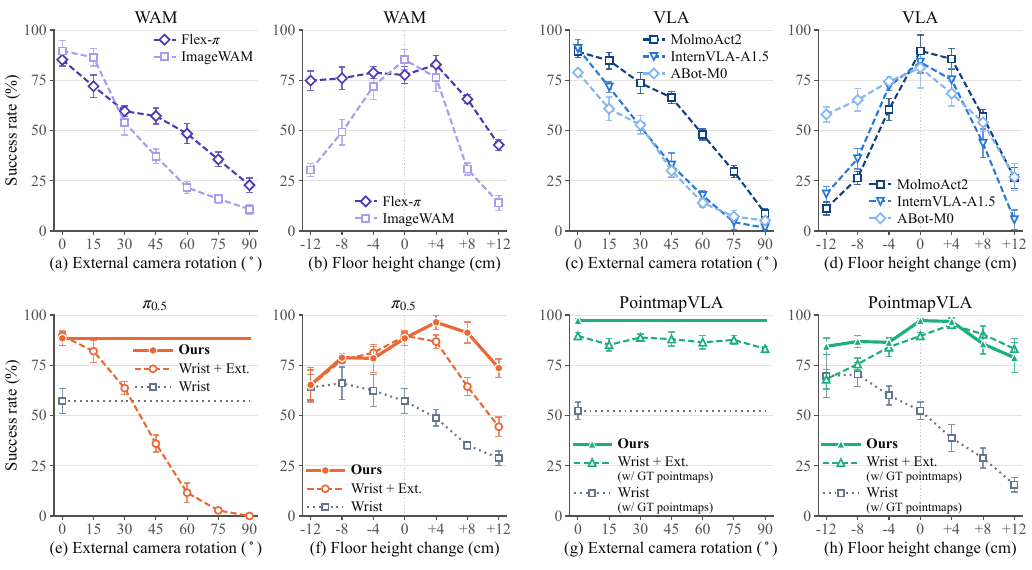}
\caption{\textbf{Policy robustness on LIBERO-RAND.} The policies using external cameras are affected by environment changes.
While PointmapVLA is less affected, it requires GT pointmaps that make the spatial relations explicit. Our method is more robust to environment changes and only uses the reconstructed 3D spatial memory.}
\label{fig:libero500_curves}
\end{figure*}

\subsection{Experimental Setup}
\label{sec:exp_setup}

\paragraph{Baselines.}
We evaluate an RGB variant of \nameMethod, Ours ($\pi_{0.5}$)~\cite{black2025pi05}, and a 3D geometry-aware variant, Ours (PointmapVLA)~\cite{hwang2026pointmapvla}.
For each backbone, we compare our variant with wrist-only policies and policies that also use an external camera for current global scene context.
In simulation, the PointmapVLA baselines receive ground-truth pointmaps, while our variant renders them from spatial memory.
We also compare other frame-memory policies~\cite{shi2026memoryvla,dai2026robomme,wang2026nativemem,yin2026simplememvla} on LIBERO-RAND by providing them with keyframes from the same wrist-camera scan for a fair comparison.
More comparisons with generalist policies are provided in supplementary~\cref{tab:libero500_full} as a benchmark reference.

\paragraph{Evaluation protocol.}
On LIBERO-RAND and Glyph, we fine-tune all methods on the same demonstrations within each benchmark.
We select checkpoints on Easy and reserve Hard and robustness layouts for testing.
We report mean success rate over 50 layouts $\times$ 5 random seeds for all the simulation tasks.
We also report mean completion times for the successful episodes in Glyph.
On the FR3, we test five policy configurations on 30 layout/prompt cases each, totaling 150 trials.
Additional results on standard LIBERO~\cite{liu2023libero}, LIBERO-Plus~\cite{fei2026liberoplus}, and RoboCasa~\cite{nasiriany2024robocasa} are provided in \mbox{supplementary~\cref{sec:supp_standard}}.

\subsection{Baseline Comparisons in Simulation}
\label{sec:exp_sim}
\label{sec:exp_libero500}
\label{sec:exp_glyph}

\paragraph{Randomized and separated layouts.}
In~\cref{tab:libero500} (left), both \nameMethod variants perform comparably to or better than policies with the same backbone and an external camera.
On Hard layouts with separated objects, matching this performance requires the policy to reach the target and basket even when their locations are outside its wrist view.
Although the frame-memory policies have seen these objects during the same scan, they cannot relate their stored frames to the arm's current position.
Our reconstruction performs this alignment in robot-base coordinates, so the policy can relate its wrist view to the target and basket in the BEV memory image.
In~\cref{fig:libero500_results} (top), PointmapVLA (wrist) and MME-VLA select the wrong object, whereas our method locates the target.

\begin{table*}[t]
\centering
\caption{\textbf{Results on Glyph.} We report success rate over 5 seeds and completion time averaged over successful episodes only. \emph{Steps} denotes the number of requested tiles in an episode. \textbf{Bold} indicates the best result in each column. We show that using 3D spatial memory with a geometry-aware backbone achieves the best success rate and the lowest completion time. }
\label{tab:glyph-v1}
\small
\setlength{\tabcolsep}{2.7pt}
\begin{tabular}{llcccccccccccc}
 & & \multicolumn{6}{c}{Success rate (\%) $\uparrow$} & \multicolumn{6}{c}{Completion time (s) $\downarrow$} \\
\cmidrule(lr){3-8}\cmidrule(l){9-14}
 & & \multicolumn{3}{c}{Easy} & \multicolumn{3}{c}{Hard} & \multicolumn{3}{c}{Easy} & \multicolumn{3}{c}{Hard} \\
\cmidrule(lr){3-5}\cmidrule(lr){6-8}\cmidrule(lr){9-11}\cmidrule(l){12-14}
Backbone & Input & 1 step & 2 steps & 3 steps & 1 step & 2 steps & 3 steps & 1 step & 2 steps & 3 steps & 1 step & 2 steps & 3 steps \\
\midrule
\multirow{3}{*}{$\pi_{0.5}$~\cite{black2025pi05}} & Wrist & 41.3 & 18.0 & 9.3 & 12.0 & 1.0 & 1.3 & 12.9 & 21.8 & 35.0 & 14.7 & 31.1 & 43.0 \\
 & Wrist + Ext. & 98.7 & 62.0 & 40.0 & 30.7 & 13.0 & 30.7 & 12.3 & 23.2 & 33.9 & 13.8 & 28.5 & 41.5 \\
 & Ours & 97.3 & 80.0 & \textbf{77.3} & 80.0 & 42.0 & \textbf{34.7} & 12.2 & 23.5 & 34.5 & 13.5 & 28.0 & 41.6 \\
\midrule
\multirow{3}{*}{PointmapVLA~\cite{hwang2026pointmapvla}} & Wrist& 62.7 & 37.0 & 8.0 & 30.7 & 22.0 & 0.0 & 12.4 & 22.5 & 36.0 & 13.8 & 29.0 & -- \\
 & Wrist + Ext.& \textbf{100} & 84.0 & 52.0 & 26.7 & 21.0 & 2.7 & 12.0 & 22.5 & 36.0 & 13.6 & 29.0 & 42.8 \\
 & Ours & \textbf{100} & \textbf{97.0} & \textbf{77.3} & \textbf{82.7} & \textbf{65.0} & 24.0 & \textbf{11.5} & \textbf{21.7} & \textbf{31.8} & \textbf{12.9} & \textbf{27.9} & \textbf{39.1} \\
\bottomrule
\end{tabular}
\end{table*}

\begin{figure*}[t]
\centering
\includegraphics[width=0.98\textwidth]{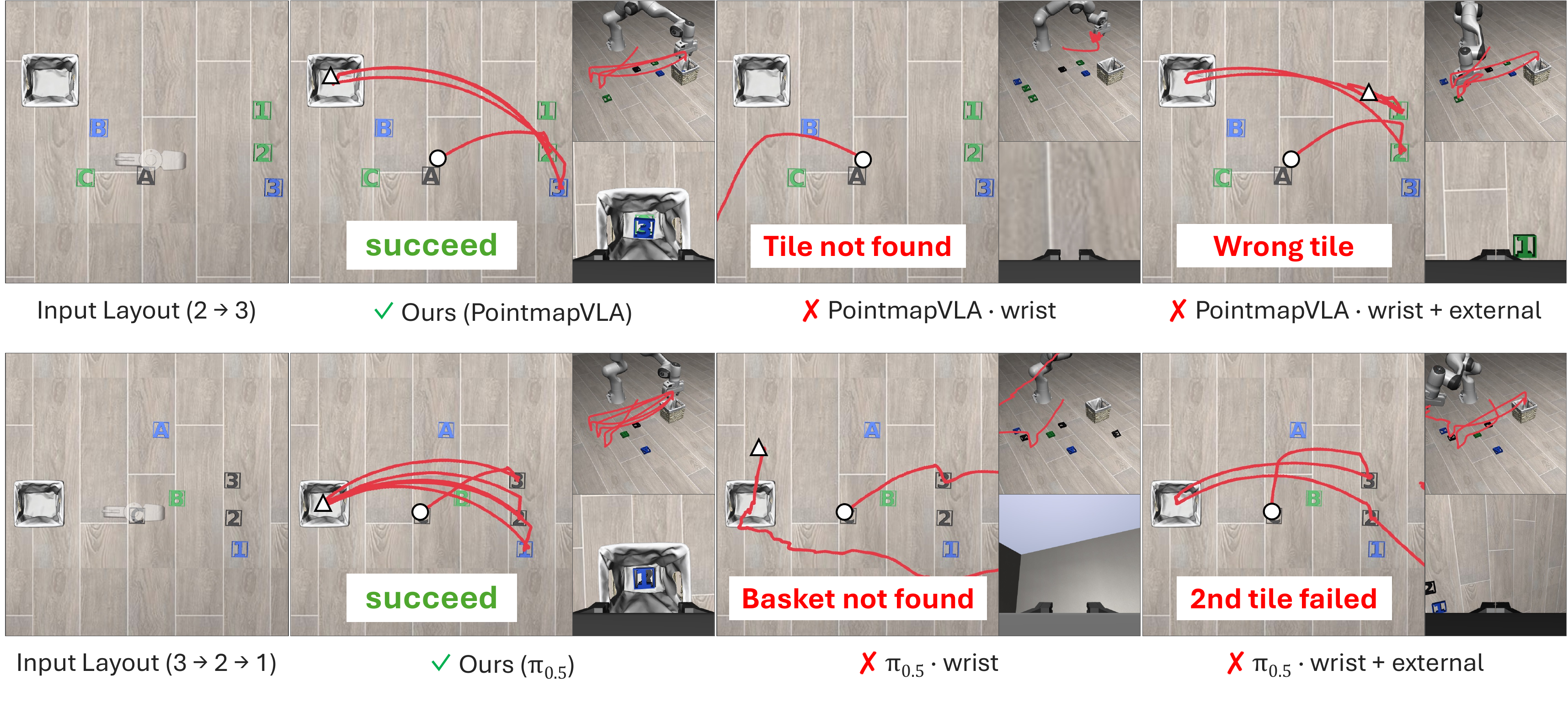}
\vspace{-0.6em}
\caption{\textbf{Qualitative results on Glyph.}
3D spatial memory supports planning in longer-horizon tasks for picking $2 \rightarrow 3$ (top) and $3 \rightarrow 2 \rightarrow 1$ (bottom). Baseline methods fail to locate tiles and baskets as tasks get longer. $\bigcirc$ and $\triangle$ mark the start and end of the episode, respectively.}
\label{fig:glyph_results}
\end{figure*}

\paragraph{Robustness to environment changes.}
\Cref{tab:libero500} (right) shows that policies using external cameras ($\pi_{0.5}$) are affected by changes in the environment.
When the floor height or viewpoint changes, the relation between an object's image appearance and its position relative to the robot also changes.
PointmapVLA is less affected when its GT pointmaps make these spatial relations explicit.
However, this GT geometry comes from the simulator and is unavailable during real-robot deployment.
To obtain the same type of spatial information on the robot, our method reconstructs the scene from a pre-task wrist-camera scan.
The failed grasp of $\pi_{0.5}$ in~\cref{fig:libero500_results} (bottom) illustrates how changes in floor height affect policies using external cameras.

\Cref{fig:libero500_curves} shows the full success rate curves under floor-height changes and external-camera rotations for the other world action model (WAM) and VLA policies with an external camera (a--d), and for the backbones we use in our paper (e--h).
Most policies with an external camera degrade quickly once the floor height or the camera pose differs from the training setup.
We attribute this to their reliance on the external view for localizing the objects, which no longer matches the training setup.
PointmapVLA is less affected, but it requires ground-truth pointmaps that make the spatial relations explicit.
In contrast, our policies do not use the external camera and rebuild the 3D spatial memory from the wrist-camera scan of the changed scene, so the camera rotation does not affect them and the floor-height change affects them much less.

\paragraph{Longer task sequences on Glyph.}
\Cref{tab:glyph-v1} shows that 3D spatial memory can outperform an external camera on longer-horizon tasks.
To complete these sequences, the policy must repeatedly leave the basket, locate the next tile, and return with it.
Each transition therefore creates another opportunity to lose the next target or basket, as seen in the failed rollouts in~\cref{fig:glyph_results}.
Our BEV memory keeps both locations available throughout these transitions, so the robot can refer to the scene layout after each pickup.
The BEV memory also improves the policy by reducing completion time.
\definecolor{Gray}{gray}{0.85}

\begin{table}[t]
\centering
\caption{\textbf{Ablation studies on LIBERO-RAND.} Top: We compare performance across different memory rendering setups.
Bottom: We add 3D pointmaps to $\pi_{0.5}$ and remove them from PointmapVLA. \colorbox{Gray}{Gray shading} denotes each backbone's default input configuration used in the main results.}
\label{tab:ablation}
\small
\renewcommand{\arraystretch}{0.94}
\setlength{\aboverulesep}{0.25ex}
\setlength{\belowrulesep}{0.4ex}
\setlength{\tabcolsep}{4pt}
\begin{tabular}{@{}lcccc@{}}
 & \multicolumn{2}{c}{$\pi_{0.5}$~\cite{black2025pi05}} & \multicolumn{2}{c}{PointmapVLA~\cite{hwang2026pointmapvla}} \\
\cmidrule(lr){2-3}\cmidrule(l){4-5}
Setting & Easy & Hard & Easy & Hard \\
\midrule
Front-view & 91.2\std{4.6} & 69.6\std{3.6} & 93.6\std{3.3} & 78.0\std{5.8} \\
Side-view & 89.6\std{3.8} & 63.6\std{3.8} & 93.2\std{3.3} & 78.0\std{5.5} \\
BEV 95\,cm & \textbf{92.0}\std{3.7} & 50.8\std{6.1} & 95.2\std{2.3} & 76.0\std{3.2} \\
BEV 110\,cm & \textbf{92.0}\std{2.4} & \textbf{70.4}\std{6.2} & \textbf{96.8}\std{1.1} & \textbf{85.2}\std{3.0} \\
BEV 130\,cm & 89.2\std{3.6} & 66.8\std{4.6} & 91.6\std{2.6} & 79.6\std{2.6} \\
\midrule
\midrule
2D input & \cellcolor{Gray}\textbf{92.0}\std{2.4} & \cellcolor{Gray}70.4\std{6.2} & 94.4\std{3.6} & 56.8\std{3.3} \\
3D input & 89.6\std{5.0} & \textbf{74.0}\std{3.7} & \cellcolor{Gray}\textbf{96.8}\std{1.1} & \cellcolor{Gray}\textbf{85.2}\std{3.0} \\
\bottomrule
\end{tabular}
\end{table}

\subsection{Ablation Studies}
\label{sec:exp_ablation}

\begin{figure*}[t]
\centering
\includegraphics[width=\textwidth]{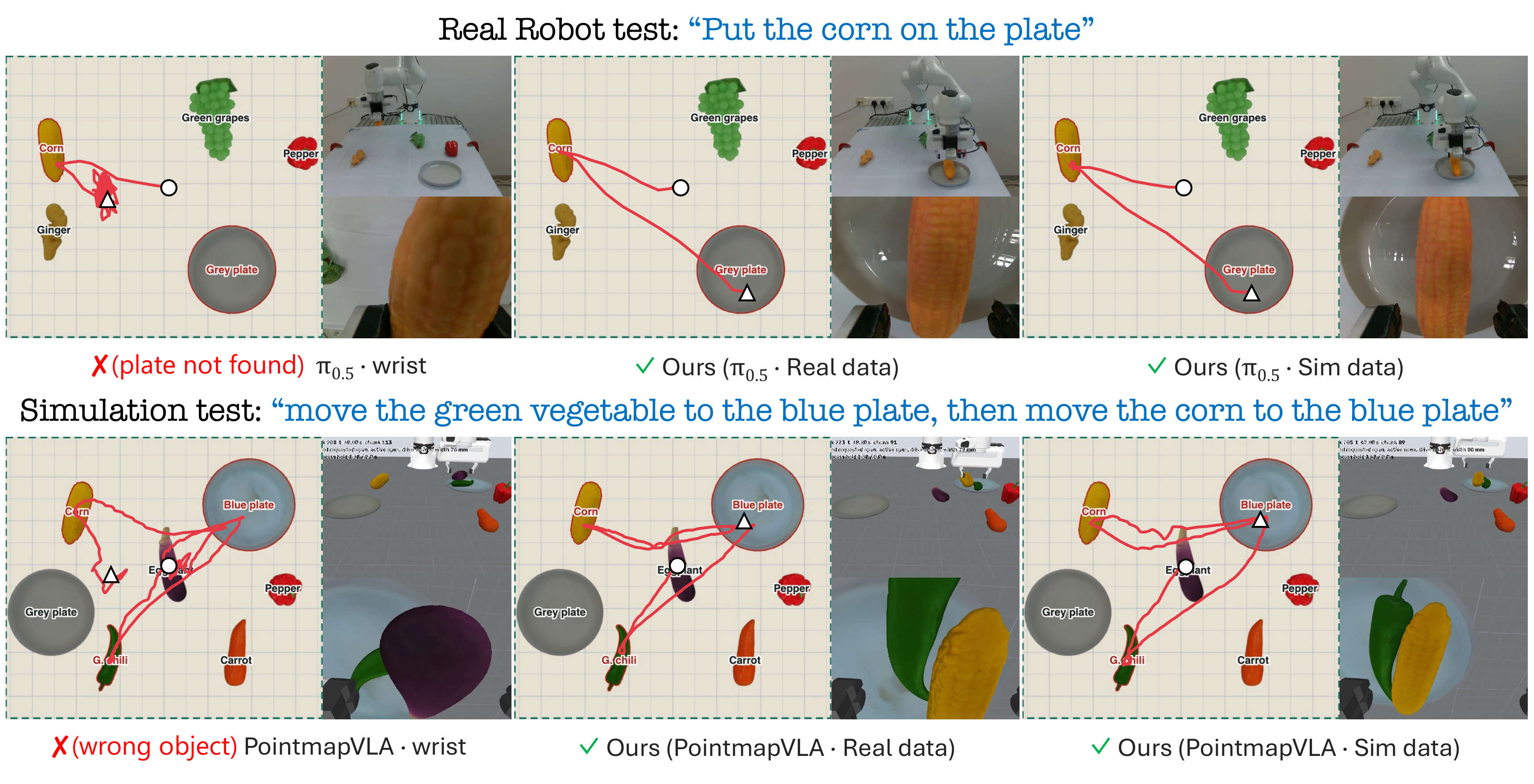}
\vspace{-2em}
\caption{\textbf{Exemplar results on the real robot and in simulation.}
Top: $\pi_{0.5}$ baseline comparisons on a real-robot layout. Bottom: PointmapVLA baseline comparisons in a simulation layout. Our method demonstrates good domain transferability even when the environments differ in appearance.  
$\bigcirc$ and $\triangle$ mark the start and end of the episode, respectively.
The external camera records the experiments and is not an input to the policy.}
\label{fig:closedloop_results}
\end{figure*}

\paragraph{Memory rendering.}
We compare our BEV memory rendering strategy with widely adopted front and side views.
\Cref{tab:ablation} (top) shows that a BEV balances full workspace coverage with sufficient object resolution and achieves the best performance.
Moreover, we find that a wider view (130\,cm) retains distant targets but leaves fewer pixels for distinguishing them, while a tighter view (95\,cm) can omit objects needed later in the task.
The rendering height should therefore be chosen for the workspace and camera projection, so that all task objects remain visible and recognizable across different deployment setups.

\paragraph{2D vs.\ 3D input.}
We analyze whether supplying 3D geometric inputs to VLA backbones helps their reasoning and execution.
\Cref{tab:ablation} (bottom) suggests that the benefit depends on the backbone's geometric pretraining.
For PointmapVLA, removing 3D inputs and using only the BEV memory image for inference results in a large performance drop.
By contrast, for the RGB-based $\pi_{0.5}$, pointmaps are a new modality not seen during pretraining.
Thus, simply adding pointmaps to the RGB-based backbone does not produce a consistent gain.
These results motivate using our spatial memory as a plug-in for more capable geometry-aware backbones.

\begin{table}[t]
\centering
\caption{\textbf{Success rates (\%) on the real robot and in simulation.} Our wrist-only policy transfers between the real robot and simulation despite differences in appearance. Note that the online 3D reconstruction required by PointmapVLA is not feasible for real-time deployment.}
\label{tab:closedloop}
\small
\renewcommand{\arraystretch}{0.94}
\setlength{\aboverulesep}{0.25ex}
\setlength{\belowrulesep}{0.4ex}
\setlength{\tabcolsep}{3pt}
\begin{tabular*}{\columnwidth}{@{\extracolsep{\fill}}llcc@{}}
Method & Train $\rightarrow$ Test & $\boldsymbol{\pi}_{0.5}$~\cite{black2025pi05} & PointmapVLA~\cite{hwang2026pointmapvla} \\
\midrule
\multicolumn{4}{c}{\textbf{Sim} (30 layouts $\times$ 5 seeds)} \\
\midrule
Wrist & Sim $\rightarrow$ Sim & 41.3\std{6.9} & 50.7\std{2.8} \\
Ours & Sim $\rightarrow$ Sim & 66.7\std{2.4} & \textbf{70.7}\std{3.0} \\
\midrule
\multicolumn{4}{c}{\textbf{Real} (30 layouts)} \\
\midrule
Wrist & Real $\rightarrow$ Real & 56.7 & -- \\
Ours & Real $\rightarrow$ Real & 93.3 & \textbf{96.7} \\
\midrule
\multicolumn{4}{c}{\textbf{Transfer} (same test protocols)} \\
\midrule
Ours & Real $\rightarrow$ Sim & 43.3\std{7.1} & 68.0\std{3.8} \\
Ours & Sim $\rightarrow$ Real & 60.0 & 60.0 \\
\bottomrule
\end{tabular*}
\end{table}

\subsection{Real-Robot and Domain Transfer Results}
\label{sec:exp_closedloop}

The real-robot results in~\cref{tab:closedloop} show the effectiveness of spatial memory during physical manipulation, where grasping can obscure the wrist camera.
In~\cref{fig:closedloop_results} (top), the grasped corn blocks the view and $\pi_{0.5}$ (wrist) cannot locate the destination plate.
The same need to recall out-of-view locations appears in the longer simulation sequence (bottom), where PointmapVLA (wrist) selects the wrong object after moving between targets. In contrast, our policies retain these locations in 3D spatial memory, allowing them to complete the task despite the limited wrist view.

We also show that policies fine-tuned only on \emph{simulated observations} can still complete many real-robot trials (see \cref{tab:closedloop} Sim $\rightarrow$ Real).
A possible explanation is that both domains use 3D spatial memory with object locations expressed. This shared representation helps the policy relate its wrist observations to the scene despite differences in appearance.
These findings show that wrist-only policies with 3D spatial memory can transfer between real and simulated environments despite differences in appearance.

\section{Application}
\label{sec:app}

\begin{figure*}[t]
\centering
\includegraphics[width=\linewidth]{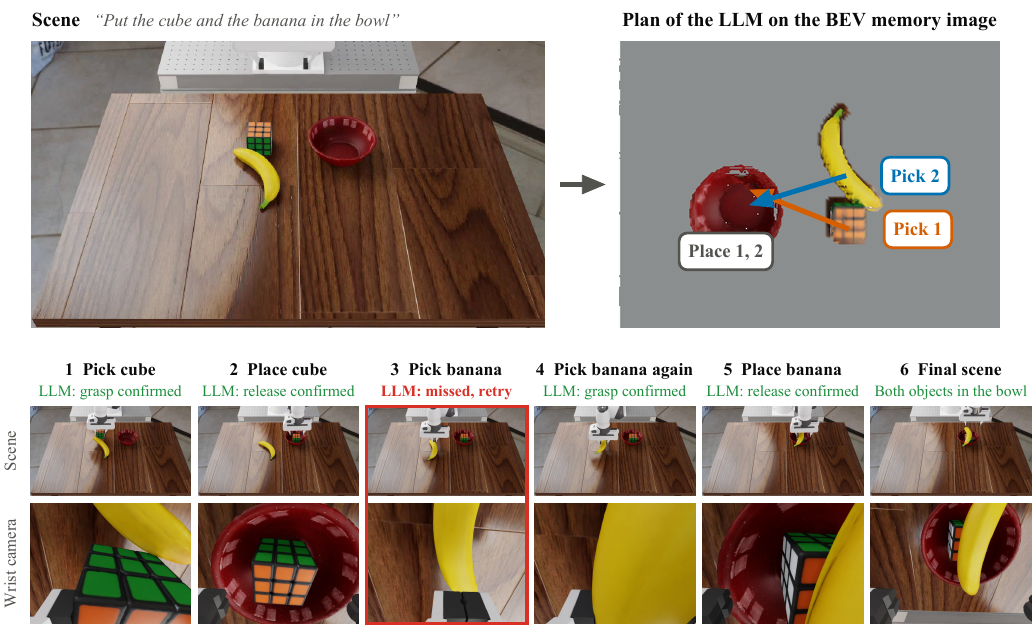}
\caption{\textbf{LLM collaboration in an unseen environment.} \emph{Top}: We offer the reconstructed 3D spatial memory to the LLM agent and let it plan where to execute pick and place. \emph{Bottom}: Using only 6 API calls for planning, verification, and one retry, the task is completed in an unseen simulated environment and with an unseen object. }
\label{fig:supp_gallery_mllm}
\end{figure*}

In this collaboration demo, we use the ChatGPT 6 Astra and Claude Opus 5.5 APIs to plan the task, and our wrist-only policy executes local pick and place skills.
To train these skills, we segment the 164 real demonstrations into 196 pick and 196 place clips, replace their instructions with the simple prompts ``pick'' and ``place'', and fine-tune Ours ($\pi_{0.5}$) on them for 40k updates. 
Given a new scene, we build the 3D spatial memory from a wrist-camera scan and extract candidate objects.
The LLM planner receives the BEV memory image annotated with object identifiers, the metric center and extent of each object, and the task instruction.
It returns an ordered list of objects with waypoints and release locations in robot-base coordinates, so that each skill starts close to its object.
After each skill, the planner compares the wrist images before and after the skill together with the gripper state, and decides whether to continue, retry, or abort.

\paragraph{Results.}
We test the instruction ``Put the cube and the banana in the bowl'' in an unseen RoboLab~\cite{yang2026robolab} scene, without using any data from this scene or of the cube for fine-tuning.
We run two layouts with both APIs and three runs each, and 9 of the 12 runs complete the full task.
A run uses 5--6 API calls at an average cost of US\$0.118.
\Cref{fig:supp_gallery_mllm} shows a run in which the planner detects a missed banana grasp from the wrist images and the nearly closed gripper, and a second pick succeeds.
In the three failed runs, the banana ends up on the rim or outside the bowl, and the planner accepts the wrong release in two of them.

\section{Related Work}
\label{sec:work}

\paragraph{Generalist policies and deployment.}
Traditional robot policies were trained for specific manipulation tasks in controlled laboratory setups~\cite{levine2016endtoend,finn2016spatial}.
Recently, robot foundation models have broadened task coverage by combining visual and language pretraining~\cite{driess2023palme,zitkovich2023rt2} with demonstrations from diverse tasks and embodiments~\cite{walke2023bridgedata,collaboration2024openx,khazatsky2024droid}.
This shared training enables generalist policies to transfer knowledge across tasks and environments~\cite{ghosh2024octo,kim2025openvla,black2025pi0,black2025pi05,nvidia2025gr00t,geminiroboticsteam2025gemini,fang2026molmoact2}.
However, deploying these models still commonly involves task- and scene-specific fine-tuning for the target robot and its camera setup~\cite{kim2025openvla,kim2025oft}.
Such fine-tuning usually uses paired observations from a wrist camera for local manipulation and fixed external cameras for global scene context.
Since the policy learns to act from these paired views, changing the camera configuration can degrade performance even when the task remains unchanged~\cite{fei2026liberoplus}.
This dependence on camera placement limits deployment flexibility across environments.
UMI~\cite{chi2024umi} addresses this issue by using wrist-camera observations for both demonstration collection and deployment.
However, without an external view to preserve global context, task objects can leave the policy's observations as the wrist camera moves or becomes occluded.
Our \nameMethod addresses this issue by preserving their locations in a persistent 3D spatial memory.

\paragraph{Geometry and spatial memory.}
Memory and 3D spatial grounding offer two complementary ways to improve the deployment robustness of fine-tuned policies.
Memory-based policies store previous images or compressed features for action prediction~\cite{shi2026memoryvla,li2026rememvla,torne2026mem,wang2026nativemem,dai2026robomme,yin2026simplememvla}.
This history provides task context when relevant objects are no longer visible in the current view.
In parallel, geometric methods register observations in a common 3D coordinate system, as in mapping~\cite{oleynikova2017voxblox} and manipulation~\cite{shridhar2023peract,gervet2023act3d,ze2024dp3,goyal2023rvt,goyal2024rvt2}.
Such grounding makes spatial relations explicit across viewpoints, reducing reliance on image appearance for localization.
To bring this grounding into pretrained models, recent work develops 3D-aware visual representations~\cite{qian2025mvp3d,jia2025lift3d} and spatial-reasoning supervision~\cite{song2025robospatial}.
For robot control, geometry-aware VLAs use explicit 3D inputs to condition action prediction~\cite{qu2025spatialvla,li2026pointvla,li2025vla3ds,fan2026any3dvla}.
For instance, PointmapVLA~\cite{hwang2026pointmapvla} pairs RGB images with metric pointmaps in robot-base coordinates and learns to interpret them through joint pretraining on robot actions and 3D spatial question answering.
3D spatial memory combines these two directions by retaining past observations at their registered scene locations, preserving context as the camera moves~\cite{gu2024conceptgraphs,yang2025mem3d,fan2025embodiedvideoagent,li2026soma}.
The concurrent work most closely related to ours is AtlasVLA~\cite{zhao2026atlasvla}, which updates spatial feature and task-progress memories on the fly for wrist-only control.
In contrast, \nameMethod builds 3D spatial memory before the task and keeps it fixed during execution.
This allows us to supply both RGB and geometric inputs in real time, making \nameMethod a versatile plug-in for real-world deployment across different VLA backbones.

\begin{figure}[t]
\centering
\includegraphics[width=\linewidth]{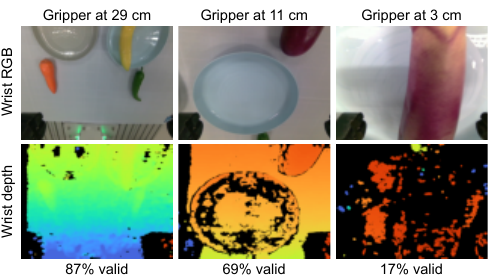}
\caption{\textbf{Live wrist depth in a real demonstration.} The depth of the wrist camera becomes invalid (black) when the gripper approaches the table or an object.}
\label{fig:supp_wrist_depth}
\end{figure}

\vspace{-1.5em}
\section{Discussion and Conclusion}
\label{sec:conclusion}
\vspace{-0.5em}
\paragraph{Accuracy vs.\ speed trade-off.}
In our simulation benchmarks, the geometry-aware backbone achieves the highest success rates in most settings.
However, simulators wait for each prediction, so these benchmarks do not reflect the inference time. 
On the real robot, the inference of PointmapVLA takes more than twice as long as that of $\pi_{0.5}$, which is not well suited for real-time deployment.
We therefore have to slow down its action playback (\cref{sec:supp_execution}), and it needs about 1.6 times as long as Ours ($\pi_{0.5}$) to complete a task.
In contrast, Ours ($\pi_{0.5}$) executes at the demonstrated speed with a comparable success rate, which makes the RGB-based backbone the more practical choice when speed matters.

\paragraph{3D spatial memory vs.\ image history.}
A simpler alternative to our memory is to store snapshots of the scene, as the frame-memory baselines do.
However, such a stored image is bound to the camera pose at which it was taken, and a single wrist image covers only a part of the workspace.
With the 3D memory, we can instead place the virtual camera freely, including views that no snapshot of the scan provides, such as the BEV of the whole workspace, and adjust it to the task.
Moreover, the 3D memory supports backbones with geometric inputs because we can render pointmaps from any camera pose.
We note that the wrist depth camera cannot provide these pointmaps, since they become mostly invalid when the gripper approaches the table or an object (see~\cref{fig:supp_wrist_depth}).

\paragraph{RGB-D vs.\ RGB-only reconstruction.}
We deliberately reconstruct the memory from wrist RGB-D images.
Our policies need the memory at metric scale in robot-base coordinates, and reconstructing metric-scale geometry from the RGB images of a single wrist camera is still challenging.
Recent feed-forward methods~\cite{wang2024dust3r,leroy2024mast3r,wang2025vggt} still struggle to recover an accurate metric scale, and multi-view stereo with COLMAP takes more than five minutes for one scan (\cref{fig:supp_recon_plate}). 
In contrast, an RGB-D sensor measures metric geometry efficiently.
During the scan, the wrist camera stays 30 to 40\,cm above the table, where its depth is reliable, so our TSDF fusion obtains an accurate memory within seconds.

\paragraph{Limitations and future work.}
Our memory keeps the scene as static at the scan, so a moved object stays at its original location in the memory.
Although this spatial memory supports our two- and three-step pick-and-place tasks, longer real-world tasks would require memory updates to capture spatial rearrangements.
An exciting direction is to update the memory online during execution~\cite{zhao2026atlasvla}, while separating the robot motion from the object motion.
Another direction is real-time collaboration with LLM agents.
In our demo (\cref{sec:app}), the robot waits about 24\,s for the plan and 7\,s for each check of the LLM, whereas our policy sends commands at 15\,Hz.
A faster agent could follow the execution continuously and correct the policy during a skill instead of only between skills.
Finally, our experiments focus on pick-and-place tasks on a table.
Since our policy needs no external camera, it can be deployed flexibly, and we plan to extend our memory to larger scenes and to tasks that are hard for humans to reach.

\paragraph{Conclusion.}
\nameMethod is a new VLA fine-tuning framework to learn robust wrist-only policies with 3D spatial memory for real-time execution.
Our persistent 3D spatial memory supplies global context across VLA backbones, allowing policies to plan and act beyond the current wrist view.
The results of our new tasks and benchmarks demonstrate \nameMethod's deployment flexibility and robustness on longer-horizon tasks. Finally, a zero-shot demonstration further showcases its potential for collaboration with LLM agents in new environments.

\par\endgroup

\clearpage
\twocolumn[{%
\renewcommand\twocolumn[1][]{#1}%
\maketitlesupplementary
\par\normalsize\normalfont
\vspace{4pt}
\noindent\rule{\textwidth}{0.4pt}\par
\vspace{4pt}
\begingroup
    \centering
    \captionsetup{type=figure}
    \includegraphics[width=\textwidth]{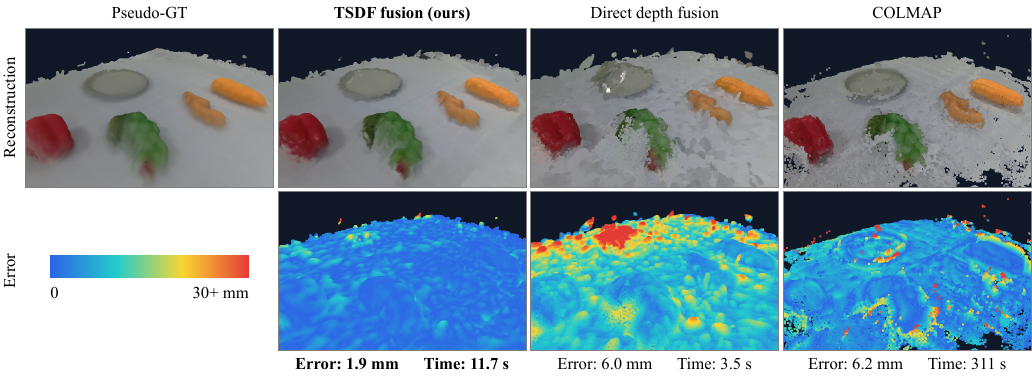}
    \caption{\textbf{Comparison of spatial memory reconstruction}. 
    We compare our memory reconstruction method with direct depth fusion and COLMAP using the reconstruction from three external RGB-D cameras as pseudo ground truth. 
    Our method balances speed and 3D accuracy, and is suitable for real-robot deployment (see \cref{sec:supp_reconstruction}). 
    }
    \label{fig:supp_recon_plate}
    \par\vspace{6pt}
\endgroup%

}]

\section{Implementation Details}
\label{sec:supp_implementation}

\subsection{Memory Reconstruction Details}
\label{sec:supp_reconstruction}
\begin{table*}[t]
\centering
\caption{\textbf{Fine-tuning configurations.} We use the released fine-tuning configuration of both backbones and only adjust the maximum number of training iterations. }
\label{tab:supp_training}
\small
\setlength{\tabcolsep}{4pt}
\begin{tabular}{@{}lcccc@{}}
\toprule
 & \multicolumn{2}{c}{LIBERO-RAND / Glyph} & \multicolumn{2}{c}{VegiReal2Sim} \\
\cmidrule(lr){2-3}\cmidrule(l){4-5}
Setting & $\pi_{0.5}$~\cite{black2025pi05} & PointmapVLA~\cite{hwang2026pointmapvla} & $\pi_{0.5}$~\cite{black2025pi05} & PointmapVLA~\cite{hwang2026pointmapvla} \\
\midrule
Initializer & pi05\_base & PointmapVLA-Pretrained & pi05\_droid & PointmapVLA-Pretrained \\
Global batch & 256 & 128 & 32 & 128 \\
Prediction horizon & 10 & 8 & 16 & 8 \\
Optimizer & AdamW & AdamW & AdamW & AdamW \\
Adam $(\beta_1,\beta_2)$ & $(0.9,0.95)$ & $(0.9,0.999)$ & $(0.9,0.95)$ & $(0.9,0.999)$ \\
Peak learning rate & $5\!\times\!10^{-5}$ & $10^{-4}$ / $10^{-5}$ & $2.5\!\times\!10^{-5}$ & $10^{-4}$ / $10^{-5}$ \\
Warm-up updates & 10k & 1.5k & 1k & 1.5k \\
After warm-up & constant & cosine to 30k & cosine to 40k & cosine to 40k \\
Schedule endpoint LR & $5\!\times\!10^{-5}$ & $10^{-6}$ & $2.5\!\times\!10^{-6}$ & $10^{-6}$ \\
Max iterations & 10k / 20k & 10k / 20k & 40k & 40k \\
EMA decay & 0.999 & --- & 0.99 & --- \\
Training seed & 42 & 42 & 42 & 42 \\
\bottomrule
\end{tabular}
\end{table*}

\suppressfloats[t]
\begin{figure}[t]
\centering
\includegraphics[width=\linewidth]{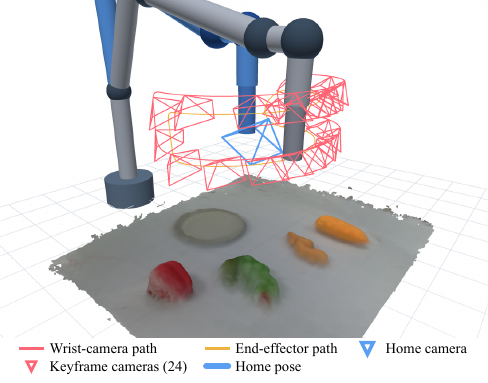}
\caption{\textbf{Visualization of wrist-camera scan trajectory.} Starting from the home pose (blue), the wrist camera follows an upper and a lower elliptical path (red) above the workspace. }
\label{fig:supp_scan_orbit}
\end{figure}

\paragraph{Scan and reconstruction.}
Before each task, the robot moves its arm along a predefined trajectory with an upper and a lower elliptical path above the workspace (see~\cref{fig:supp_scan_orbit}).
The scan takes approximately 30\,s on the real robot, from which we select 24 RGB-D keyframes.
We mask out the robot, fuse the RGB-D observations into TSDF voxel grids~\cite{millane2024nvblox} at a voxel size of 5\,mm, and extract the textured mesh (\cref{sec:reconstruction}). 
On the real robot, the camera heights of the two paths are approximately 0.40 and 0.30\,m.
In simulation, we follow the same steps with the rendered depth, and for LIBERO-RAND and Glyph we raise the trajectory by 15\,cm and move it 10\,cm toward the robot to cover their larger workspace.
We use the same trajectory for the demonstrations and the evaluation.

\begin{figure*}[p]
\centering
\rotatebox{90}{\begin{minipage}{0.98\textheight}
\centering
\includegraphics[width=\linewidth,height=0.905\textwidth,keepaspectratio]{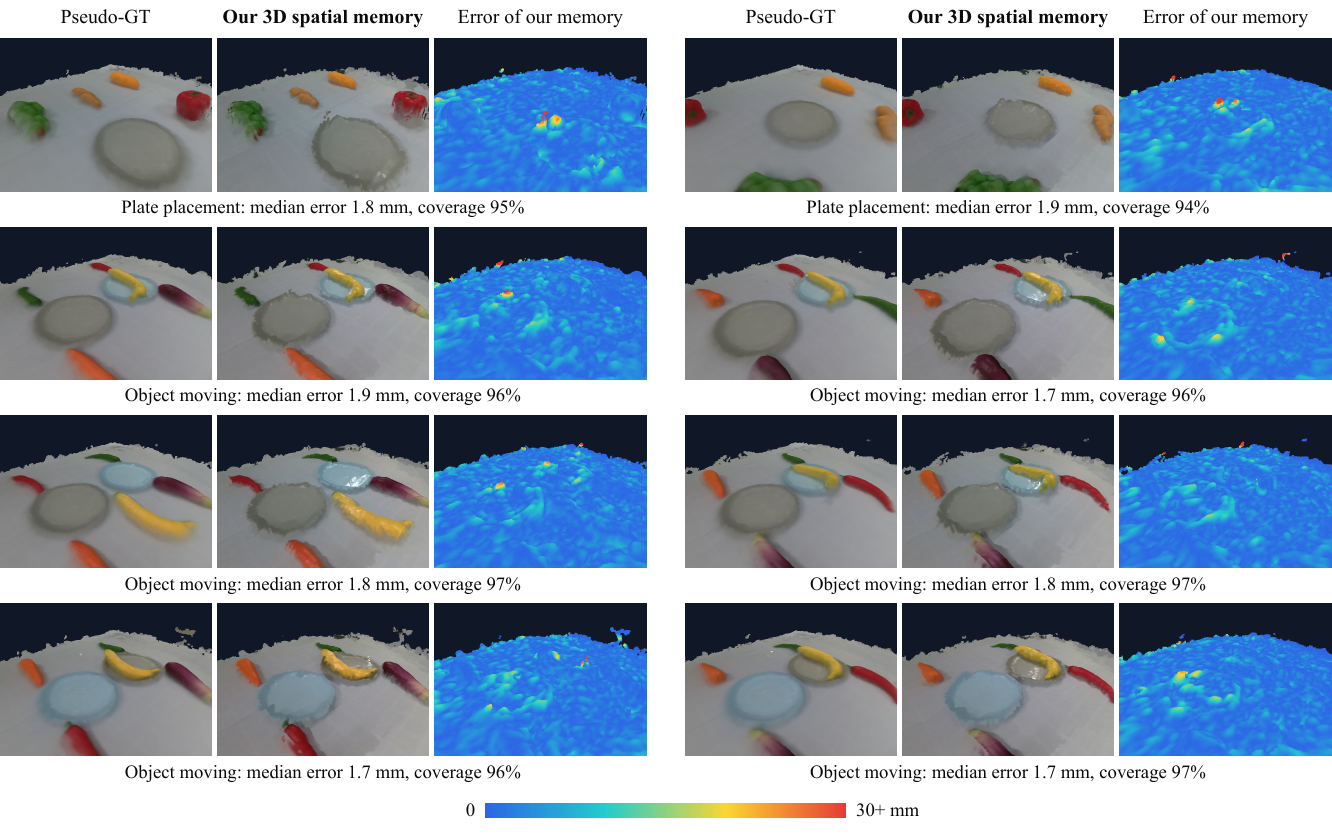}
\caption{\textbf{RGB-D reconstruction of real scans.} We show the pseudo-GT, our 3D spatial memory, and its error against the pseudo-GT.}
\label{fig:supp_real_recon}
\end{minipage}}
\end{figure*}

\paragraph{Choice of reconstruction method.}
We compare our method with two alternatives on the same 24 keyframes of a real scan in our VegiReal2Sim setup.
\textbf{Direct depth fusion} back-projects all RGB-D pixels and averages them in 2\,mm voxels, and \textbf{COLMAP}~\cite{schoenberger2016sfm,schoenberger2016mvs} runs dense multi-view stereo with the measured camera poses.
Since the real scene has no ground truth, we reconstruct a pseudo ground truth (pseudo-GT) using the RGB-D images from the wrist and three external cameras.
As shown in~\cref{fig:supp_recon_plate}, while direct depth fusion is faster in reconstruction, it keeps the noise from the wrist depth images, with an error of 6.0\,mm.
COLMAP recovers fine details but is not more accurate (6.2\,mm) and takes 311\,s, which makes it unsuitable for real-robot deployment.
Our TSDF fusion strikes a balance between speed and quality (1.9\,mm in 12\,s) and is suitable for the robot manipulation use case.
We present more reconstruction results and examples in~\cref{fig:supp_real_recon}.

\begin{figure}[t]
\centering
\includegraphics[width=\linewidth]{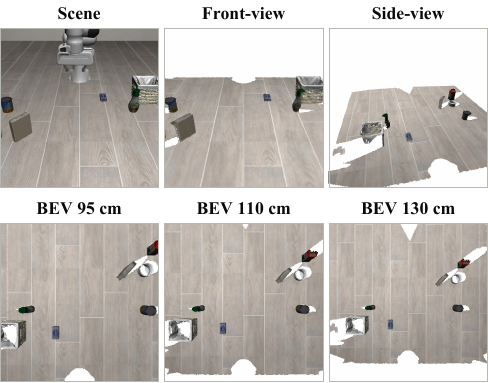}
\caption{\textbf{Visualization of memory renderings in~\cref{tab:ablation}.} The rendering height affects the workspace coverage and the object size. We choose 110\,cm for our experiments on LIBERO-RAND. }
\label{fig:supp_memory_views}
\end{figure}

\paragraph{Memory rendering.}
We use a virtual camera with $60^\circ$ FoV looking straight down on the workspace to render the BEV memory image.
The rasterizer produces a $512\times512$ RGB image.
For PointmapVLA, we additionally render a $256\times256$ memory pointmap in robot-base coordinates and a wrist pointmap at the current wrist-camera pose.
The rendering height affects the workspace coverage and the object size. 
\Cref{fig:supp_memory_views} shows the other rendering setups we compare in~\cref{tab:ablation}.
We found that 110\,cm best fits LIBERO-RAND, while we use a height of 80\,cm for Glyph and the real robot.

\subsection{Model Fine-Tuning and Inference}
\label{sec:supp_training}
We fine-tune each backbone from its released checkpoint and follow its default configuration, action representation, and training loss.
We inject our BEV memory image through the original input slots for the external camera.
For PointmapVLA, we additionally supply the memory and wrist pointmaps through its existing geometric inputs.
\Cref{tab:supp_training} lists the fine-tuning configurations.

\begin{figure*}[t]
\centering
\includegraphics[width=\textwidth]{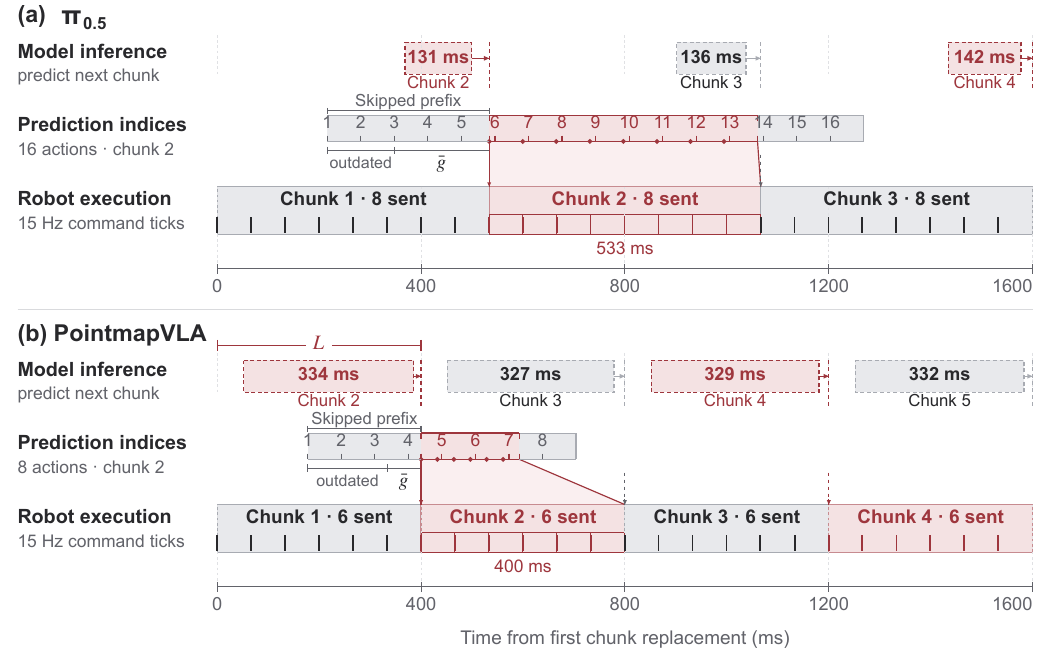}
\caption{\textbf{Visualization of our time-aligned controller on FR3.} 
In this example, the inference of $\pi_{0.5}$ and PointmapVLA takes 131 and 334\,ms on our RTX 4090 PC, which would cause pauses on a robot that expects a command every 66.7\,ms (15\,Hz). For each predicted action chunk, we skip the outdated actions and issue only 8 ($\pi_{0.5}$) and 6 (PointmapVLA) actions to reduce the pauses.}
\label{fig:execution_timeline}
\end{figure*}

\paragraph{Baseline evaluation protocol.}
For all the models trained on LIBERO-RAND and Glyph, we save a checkpoint every 1k updates and select the checkpoint with the most successes on the 50 Easy test cases.
We then evaluate the selected checkpoint with 5 random seeds on all test splits.
For the frame-memory baselines, we fine-tune MemoryVLA~\cite{shi2026memoryvla}, MME-VLA~\cite{dai2026robomme}, NativeMEM~\cite{wang2026nativemem}, and SimpleMemVLA~\cite{yin2026simplememvla} with the same LIBERO-RAND demonstrations using their own training recipes and wrist observations only.
To give them access to the scene observations that we use to reconstruct our memory, we pin the keyframes of the wrist-camera scan in their memory throughout the episode (24 keyframes, and 6 for SimpleMemVLA to save computation).

\subsection{Real-Robot Deployment}
\label{sec:supp_franka}
\label{sec:supp_execution}
\paragraph{Hardware and calibration.}
We deploy our learned policies on a 7-DoF Franka Research 3 (FR3) with a Franka Hand and a wrist-mounted RealSense D405, which records aligned RGB-D images at $640\times480$ and 30\,Hz.
The policies run on an RTX 4090 and send commands at 15\,Hz.
Our memory is defined in robot-base coordinates, so we need the pose of the wrist camera in these coordinates.
First, a hand-eye calibration with a ChArUco board fixed on the table gives the constant transform $T_e$ between the end effector and the wrist camera.
During the scan and the execution, the robot reports its end-effector pose $T_b(t)$ through proprioception, and composing the two gives the camera pose $T_w(t)$ in~\cref{eq:voxel_projection}.
With the same board, we also calibrate the position of the robot base relative to the external cameras, which we only use for the pseudo ground truth in~\cref{sec:supp_reconstruction} and the digital replicas in~\cref{sec:supp_sam3d}.

\paragraph{Online inference and real-time execution.}
The robot expects a new command every 66.7\,ms (15\,Hz), but one inference takes about two command periods for $\pi_{0.5}$ and five for PointmapVLA (\cref{tab:runtime}).
If the robot waited for each prediction, it would pause after every action chunk.
We therefore run the inference in parallel with the execution~\cite{black2025rtc} (see~\cref{fig:execution_timeline}).
While the robot executes the current chunk, the policy already predicts the next chunk from a new wrist image, and the new chunk takes over as soon as it is ready.
However, the arm keeps moving during the inference, so the first actions of the new chunk are already outdated at the takeover.
Following UMI~\cite{chi2024umi}, we skip these outdated actions and start the new chunk using the action that matches the takeover time.
The arm also trails its commands by a small delay~\cite{chi2024umi}, and without correcting for it, each new chunk would set the commanded path slightly back.
We measure this delay at every takeover.
For instance, in~\cref{fig:execution_timeline}, it is about 2.8 actions (0.2\,s) for $\pi_{0.5}$ and 1.0 actions (0.14\,s) for PointmapVLA.
$\pi_{0.5}$ predicts 16 actions, and we request a new prediction every eight commands, so each chunk executes eight actions and the remaining ones cover the inference time.
PointmapVLA predicts only eight actions, which is not enough at this speed, so we slow down its playback as described next.

\begin{figure*}[t]
\centering
\includegraphics[width=\textwidth]{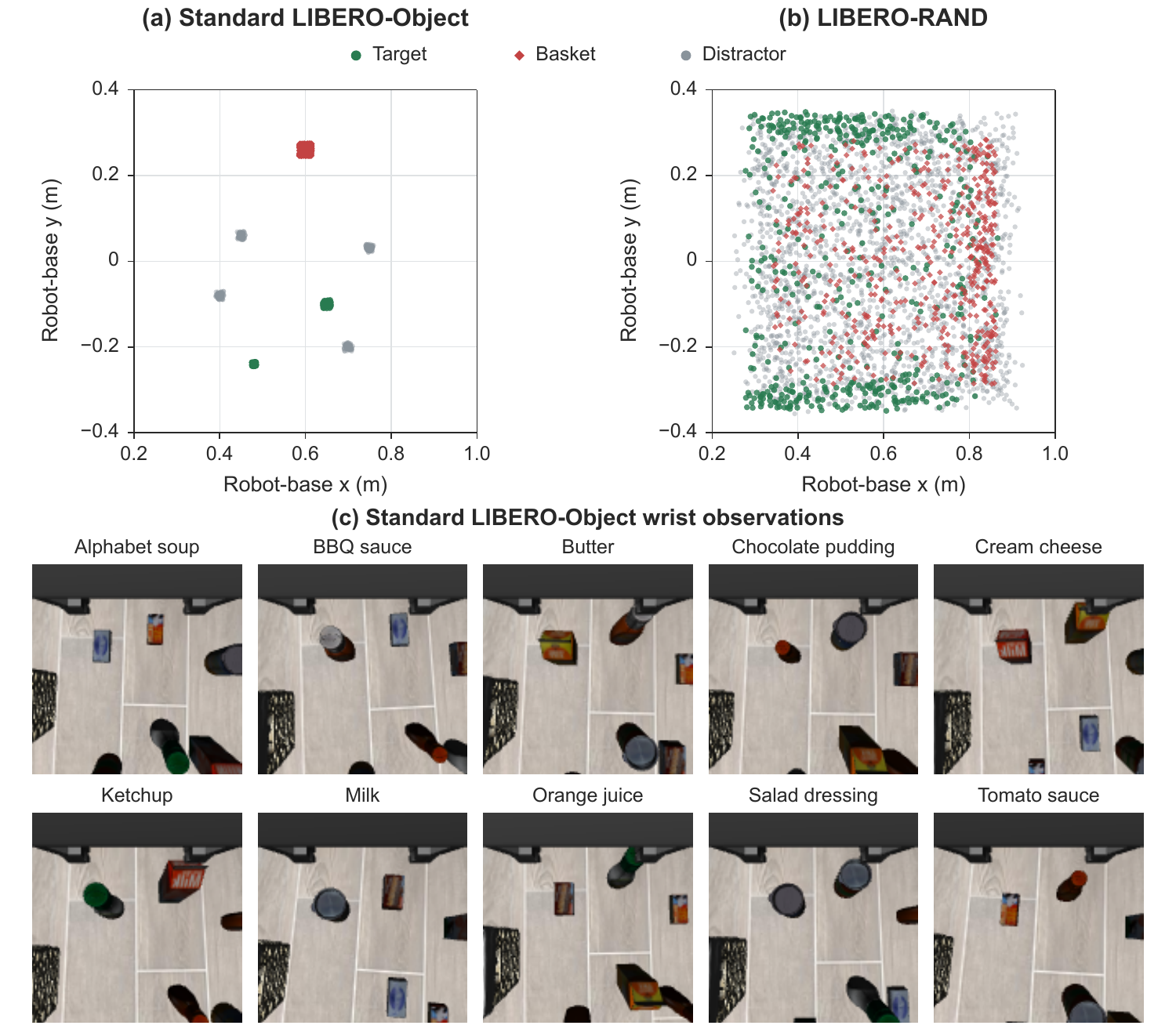}
\caption{\textbf{LIBERO layouts and wrist observations.} (a) Standard LIBERO-Object only uses 6 fixed positions for placing objects and the basket position is also fixed. (b) Our LIBERO-RAND has fully randomized layouts to evaluate policies' generalization capabilities. (c) All the test cases in LIBERO-Object share the same object layout, so the wrist camera alone can locate all the objects, which saturates the performance.}
\label{fig:libero_layout_visibility}
\end{figure*}

\paragraph{Playback rate for short action chunks.}
We show how we obtain the slowed-down playback rate $r \in [0,1]$ of PointmapVLA with the example in~\cref{fig:execution_timeline} (b).
Let $L$ denote the number of commands from the request to the takeover of the new chunk.
In the figure, chunk 2 is requested at 0\,ms and takes over at 400\,ms, so $L=6$.
This delay consists of the inference time (about five command periods) and the waits for a new camera image and for the next command.
After its takeover, chunk 2 has to last for another $L$ periods until chunk 3 takes over at 800\,ms.
At the demonstrated speed of one action per command, a chunk thus needs about $2L=12$ actions.
Since PointmapVLA predicts only $H=8$ actions, the robot would run out of actions and wait before every takeover.
Therefore, we slow down the predicted actions with a rate $r<1$ by interpolating between neighboring actions.
At this rate, up to $rL$ actions of a new chunk are outdated at its takeover, and the arm trails its commands by another $\bar g$ actions.
The chunk skips both parts (marked as outdated and $\bar g$ in the figure) and executes another $rL$ actions until the next takeover (the highlighted indices).
Since $H$ actions span $H-1$ steps, this fits into one chunk if $2rL+\bar g\le H-1$, which gives
\begin{equation}
    r=\frac{H-1-\bar g}{2L}.
    \label{eq:playback_rate}
\end{equation}
We measure $L$ and $\bar g$ at every takeover and use their running averages, where $L$ stays close to six on our setup since the inference time is stable.
In the figure, $H=8$, $L=6$, and the measured $\bar g$ is about one action, which gives $r\approx0.5$, in line with the 0.49 actions per command of the recorded playback.
This reduces the pauses and makes the trajectory smoother at the cost of a slower arm motion.

\section{Dataset and Task Creation}
\label{sec:supp_datasets}

\subsection{LIBERO Layout Analysis and Issues}
\label{sec:supp_libero_layouts}
\begin{figure*}[t]
\centering
\includegraphics[width=\textwidth]{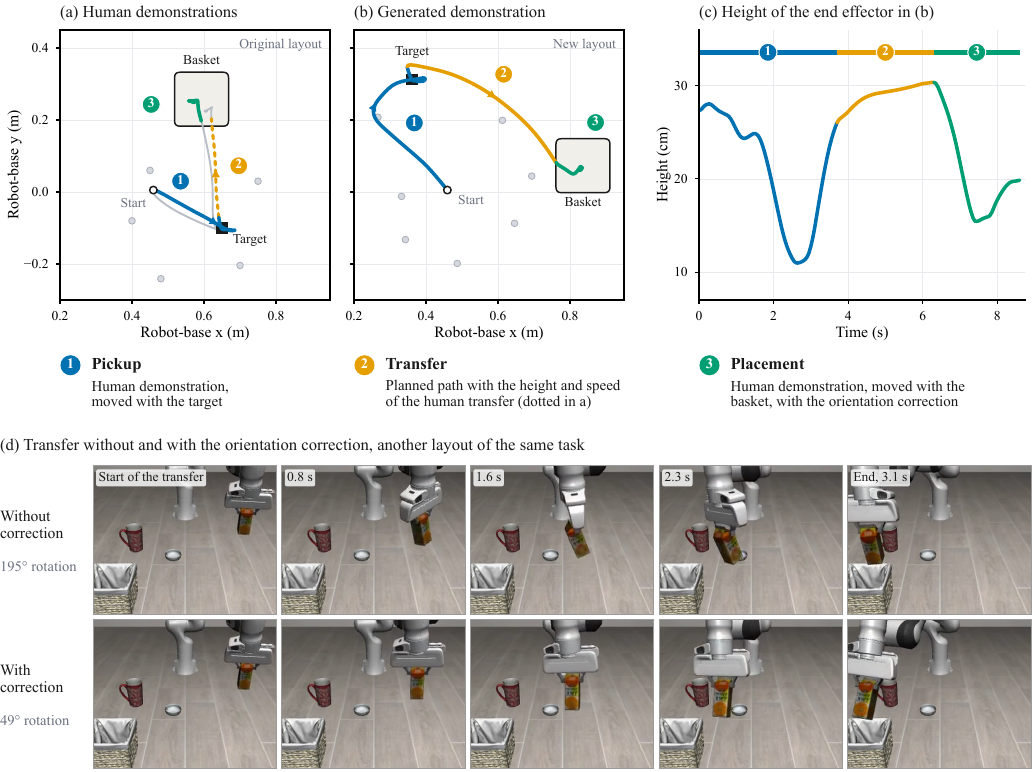}
\caption{\textbf{LIBERO-RAND trajectory generation.} (a) We first extract the human teleoperation of pickup (blue) and placement (green) from the original LIBERO episode. (b) Next, we randomly move the positions of the target and the basket and add more distractors. We solve a new transfer path (orange) to connect the two segments with (c) the height and speed of the human demonstration. (d) We also correct the gripper orientation to avoid unnatural robot manipulation.}
\label{fig:supp_demo_generation}
\end{figure*}

\Cref{fig:libero_layout_visibility} compares the object location distribution of standard LIBERO-Object~\cite{liu2023libero} with that of our LIBERO-RAND.
Within each LIBERO-Object layout, the initial target and basket positions vary by less than 2 and 3\,cm per axis, and the initial wrist images already contain sufficient cues about the scene (\cref{fig:libero_layout_visibility} (c)).
As can be seen in~\cref{tab:libero-full}, the wrist-only baselines achieve 98.3\% and 99.7\% success on LIBERO-Object.
Such saturated success rates on fixed layouts do not necessarily indicate robustness or generalization of the policies.
To address this issue, LIBERO-RAND randomly samples the object positions over a $70\times76$\,cm region and ensures that each test layout is an unseen layout (\cref{fig:libero_layout_visibility} (b)).
We also ensure that the target and the basket are sufficiently separated, so that the wrist camera has to move to locate the target and the basket.

\subsection{LIBERO-RAND}
\label{sec:supp_libero_creation}
\paragraph{Demonstration generation.}
The original LIBERO provides human demonstrations only for its fixed layouts.
To generate training episodes for our LIBERO-RAND, we develop an automatic demonstration augmentation pipeline for any random layout.
We keep the ten LIBERO-Object instructions and sample 50 training layouts per task, each with the target, the basket, and distractors at random positions.
Following MimicGen~\cite{mandlekar2023mimicgen}, we then compose each demonstration from human LIBERO-Object demonstrations in three steps (see~\cref{fig:supp_demo_generation}).
The pickup and the placement are motions relative to the target and the basket, so we reuse the human segments and move them together with these two objects.
The transfer in between depends on the new layout, so we plan a collision-free path with cuRobo~\cite{sundaralingam2023curobo} and retime it to the height and speed of the human transfer.
We only keep demonstrations that complete the task, which gives 500 training demonstrations with 82,411 frames at 20\,Hz.

\paragraph{Orientation correction.}
In real-world human teleoperation, the orientation of the gripper rarely changes.
However, in a new layout, the solved arm trajectory may turn the gripper by a large angle when carrying the object, which does not look like human teleoperation (see~\cref{fig:supp_demo_generation} (d)).
We therefore constrain the gripper rotation during the transfer.
To achieve this, we apply one constant rotation to the gripper over the whole placement segment, such that the gripper enters the basket close to its orientation after the pickup while the object keeps its path.
In this example, the correction reduces the gripper rotation during the transfer from 195$^\circ$ to 49$^\circ$.

\begin{figure*}[p]
\centering
\rotatebox{90}{\begin{minipage}{0.98\textheight}
\centering
\includegraphics[width=\linewidth,height=0.905\textwidth,keepaspectratio]{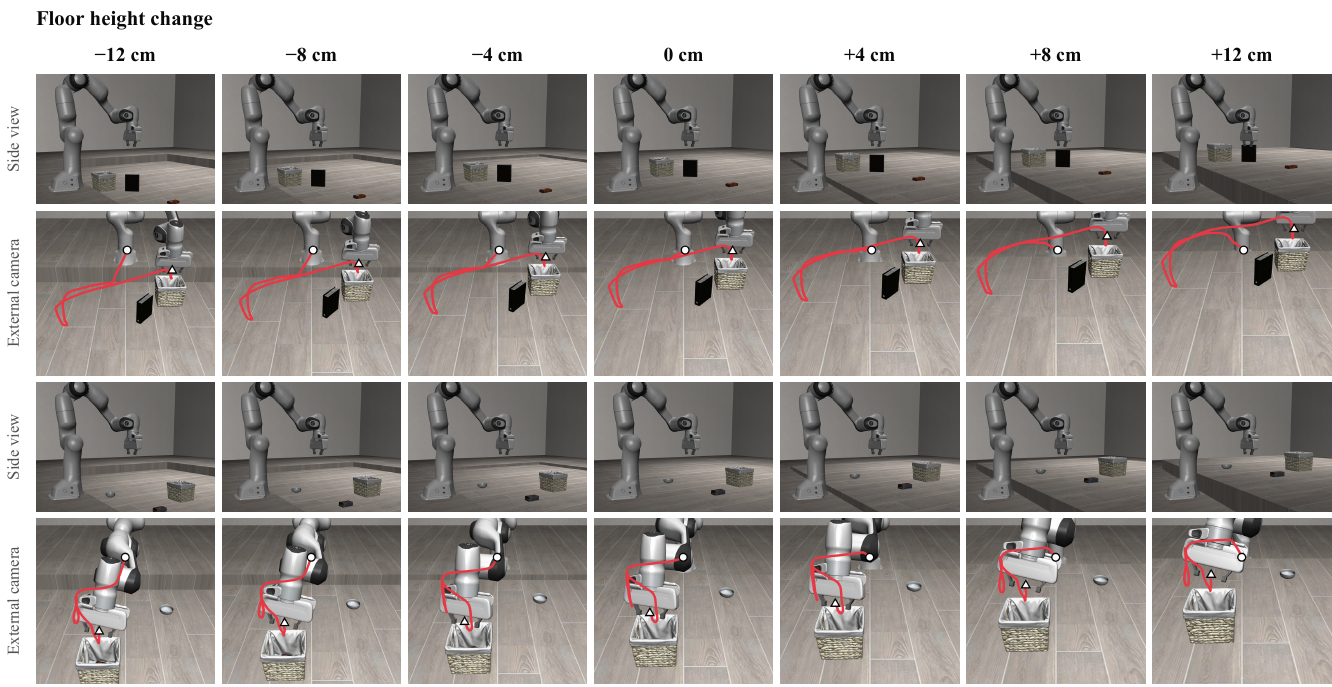}
\caption{\textbf{Floor-height changes in LIBERO-RAND.} The support surface and all objects move together by $-12$ to $+12$\,cm.}
\label{fig:supp_env_floor}
\end{minipage}}
\end{figure*}

\begin{figure*}[p]
\centering
\rotatebox{90}{\begin{minipage}{0.98\textheight}
\centering
\includegraphics[width=\linewidth,height=0.905\textwidth,keepaspectratio]{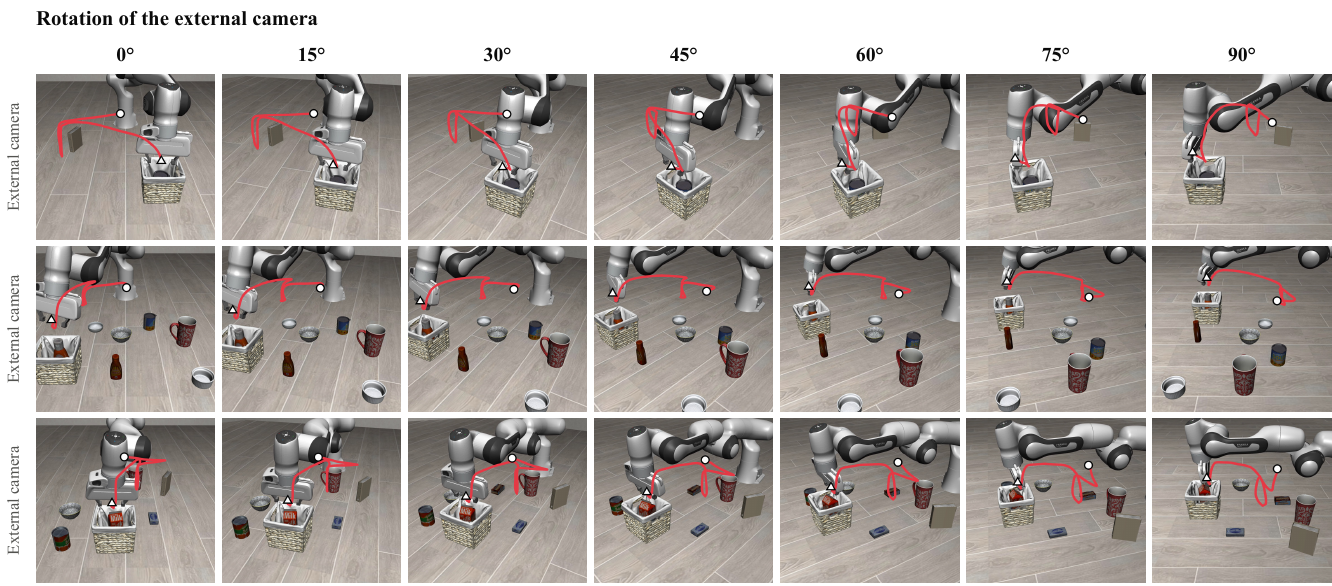}
\caption{\textbf{Rotation of the external camera in LIBERO-RAND.} The external camera rotates by 0 to 90$^\circ$ about the vertical axis.}
\label{fig:supp_env_camera}
\end{minipage}}
\end{figure*}

\paragraph{Evaluation splits.}
Our final dataset contains 500 training episodes, 50 Easy layouts, 50 Hard layouts, and 50 layouts for the robustness tests.
The Easy layouts follow the training distribution, while the Hard layouts sample the objects over a larger region of $80\times110$\,cm, placing the target and the basket at least 50\,cm apart.
For the robustness tests, we collect 50 Easy layouts that our demonstration generator can solve at all floor heights from $-12$ to $+12$\,cm.
During inference, we either shift the floor together with the objects or rotate the external camera about the vertical axis (see~\cref{fig:supp_env_floor,fig:supp_env_camera}).

\subsection{Glyph}
\label{sec:supp_glyph_creation}
\begin{figure}[t]
\centering
\includegraphics[width=\linewidth]{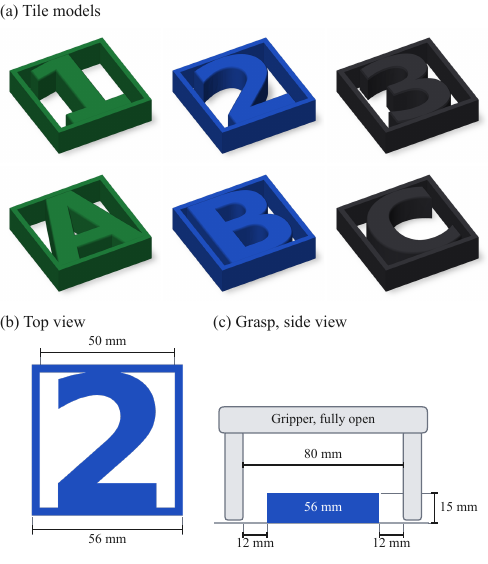}
\caption{\textbf{3D Glyph tile design.} We design 3D-printable glyph tiles that fit the Franka gripper well during grasping. }
\label{fig:supp_glyph_tiles}
\end{figure}

\paragraph{Task design.}
Glyph tests longer-horizon tasks, in which the policy places up to three digit tiles into a basket in a requested order.
Each scene contains three digit tiles (1, 2, and 3), three distractor tiles with the letters A, B, and C, and a basket.
There are 11 instructions that request one, two, or three digits, \eg, to place digit 1 in the basket and then digit 3.
The policy receives the full instruction throughout the episode and never the current subgoal.
To make all tiles equally easy to grasp, we design each character in a square frame of 56\,mm width and 15\,mm height (see~\cref{fig:supp_glyph_tiles}).
Each tile is one piece that can also be 3D printed.
We sample the tile colors independently, so the colors do not reveal the requested order.
An episode succeeds only if all requested tiles end up in the basket in the instructed order, within 17.5\,s per requested tile.

\begin{figure*}[p]
\centering
\includegraphics[width=\linewidth,height=0.90\textheight,keepaspectratio]{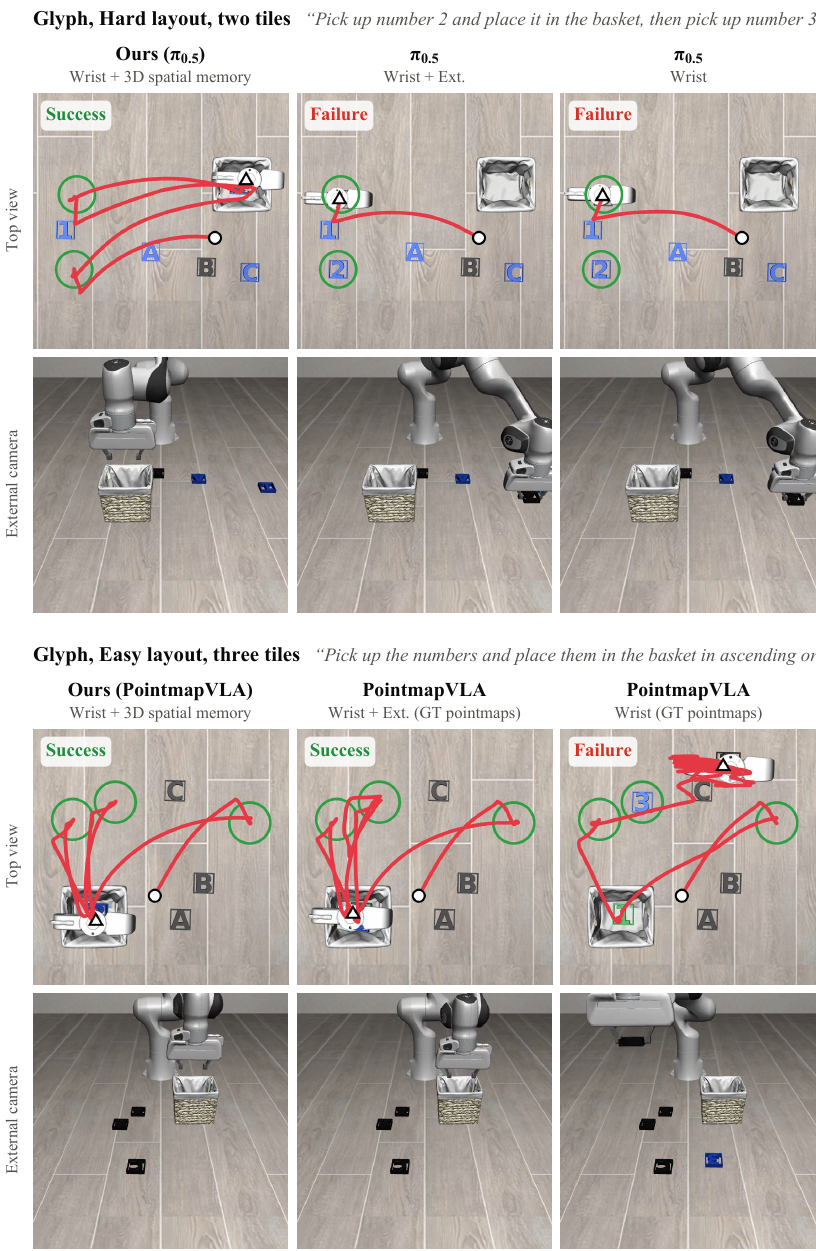}
\caption{\textbf{Qualitative comparison on Glyph.}}
\label{fig:supp_compare_glyph}
\end{figure*}

\paragraph{Layouts and demonstrations.}
We follow LIBERO-RAND to randomly sample the positions of all tiles and the basket, and generate the demonstrations by connecting consecutive pickups and placements with our augmentation pipeline.
The Easy layouts follow the training distribution, while in the Hard layouts, we place the digits and the basket on opposite sides of the workspace.
The dataset contains 500 training episodes with 219,431 frames and 50 episodes each for Easy and Hard, of which 30\%, 40\%, and 30\% are for one, two, and three tiles.
We show qualitative comparisons on Glyph in~\cref{fig:supp_compare_glyph}.

\subsection{VegiReal2Sim}
\label{sec:supp_vegireal_collection}
\begin{figure}[t]
\centering
\includegraphics[width=\linewidth]{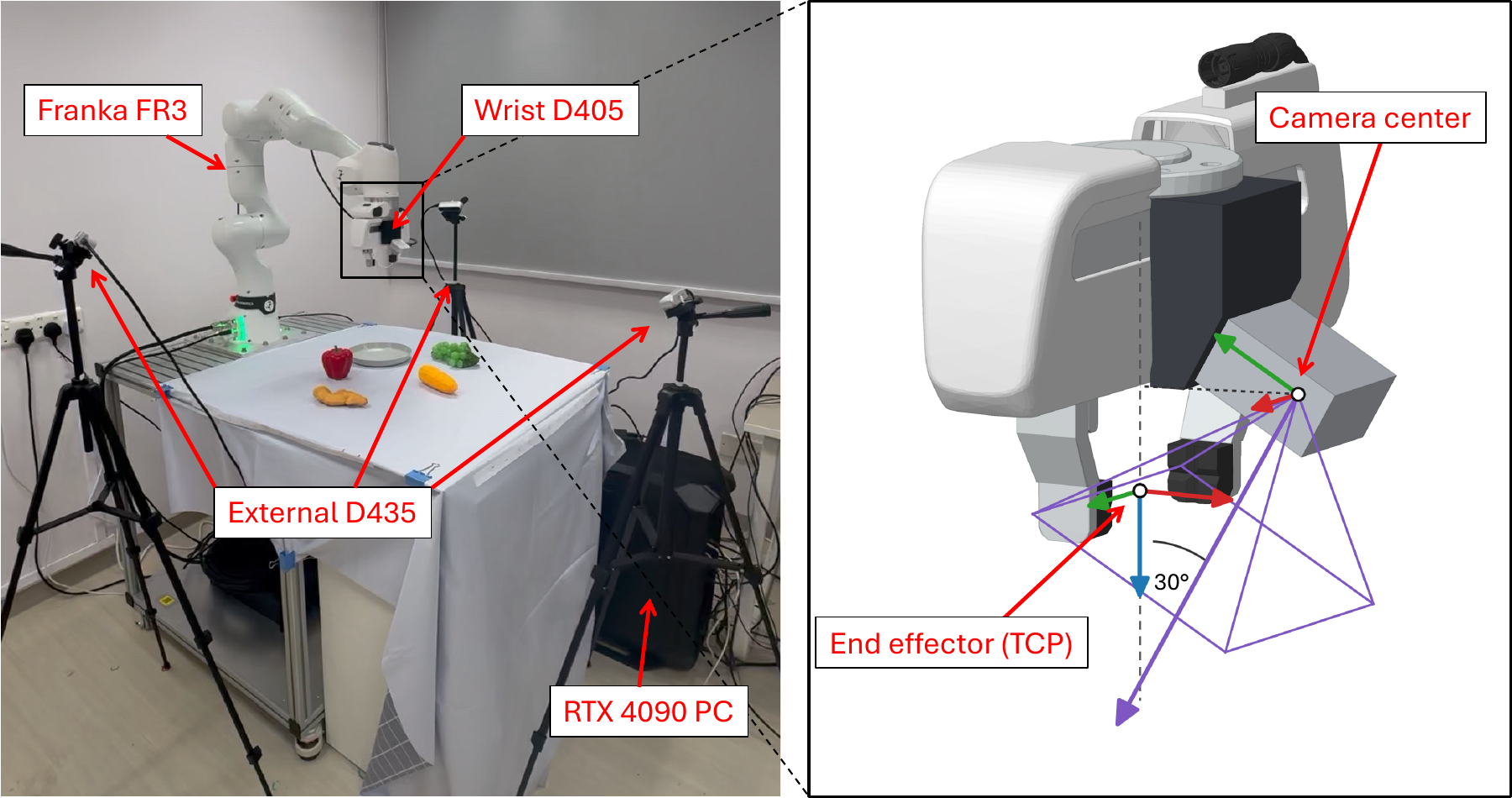}
\caption{\textbf{VegiReal2Sim capture setup.} We use a Franka FR3 with a wrist-mounted D405 and three external D435 cameras for recording our demonstrations in 4D. The wrist camera (right) is tilted by $30^\circ$ toward the gripper. }
\label{fig:supp_capture_setup}
\end{figure}

\begin{figure}[t]
\centering
\includegraphics[width=\linewidth]{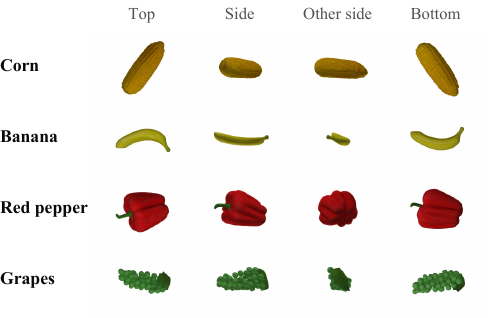}
\caption{\textbf{3D assets in simulation.} We reconstruct 3D objects using SAM 3D and fit their scales and orientations for each demonstration. }
\label{fig:supp_gallery_assets}
\end{figure}
\begin{figure*}[t]
\centering
\includegraphics[width=\textwidth]{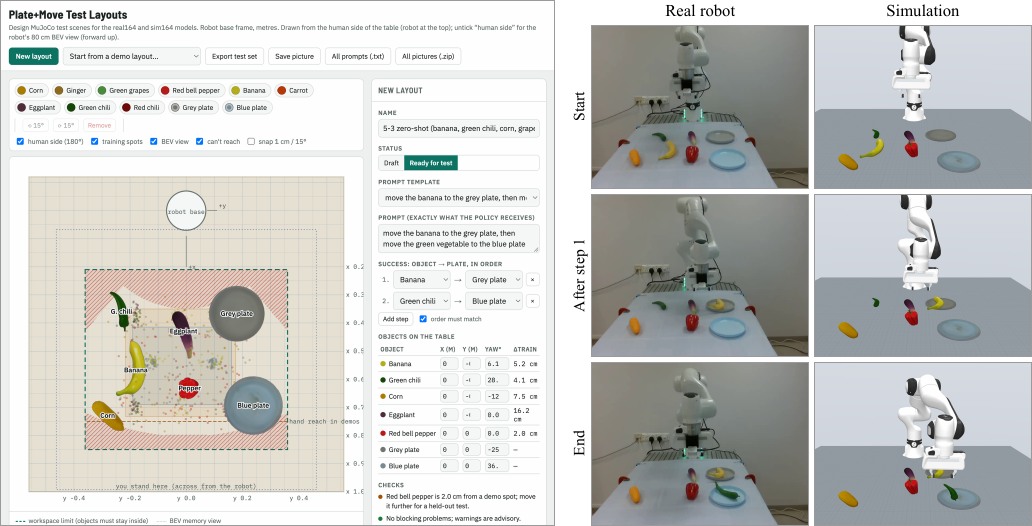}
\caption{\textbf{Layout design interface.} To make sure our test cases are consistent across policies and reproducible, we design our test layouts with an interactive UI so that each setting can be tested both on the real robot and in simulation. }
\label{fig:supp_layout_ui}
\end{figure*}

We build VegiReal2Sim to study the transfer between the real robot and simulation.
It consists of real-robot demonstrations, a digital replica of each demonstration, and test layouts that we can set up in both domains.

\paragraph{Real-robot recording.}
We collect the demonstrations with VR teleoperation on the FR3 setup in~\cref{sec:supp_franka} (see~\cref{fig:supp_capture_setup}).
Before each demonstration, the robot scans the initial scene with its wrist camera.
The dataset contains 100 plate-placement and 64 object-moving demonstrations with 12 instructions and 51,481 frames at 15\,Hz.

\paragraph{Digital replicas with SAM 3D.}
\label{sec:supp_sam3d}
To bring each demonstration into simulation, we first reconstruct its objects with SAM 3D Objects~\cite{chen2025sam3d} from an RGB image, the object mask from SAM~2~\cite{ravi2025sam2}, and the recorded depth.
Since the predicted mesh does not necessarily have the correct size, we refine its pose, scale, and shape to match the silhouettes and depth measurements of the wrist and external cameras (see~\cref{fig:supp_gallery_assets}).

\paragraph{Paired simulated observations.}
With the replica, we pair every real demonstration with simulated observations of the same motion.
We replay the recorded joint trajectory in MuJoCo~\cite{todorov2012mujoco}, verify that the replica supports the demonstrated manipulation, and render the scan and the wrist views with the calibrated camera.
The two domains thus share the instructions, states, and actions, and differ only in the wrist images and the memory.
Note that the simulation does not model sensor noise, and its contact parameters are only approximate.

\begin{figure*}[p]
\centering
\includegraphics[width=\linewidth,height=0.90\textheight,keepaspectratio]{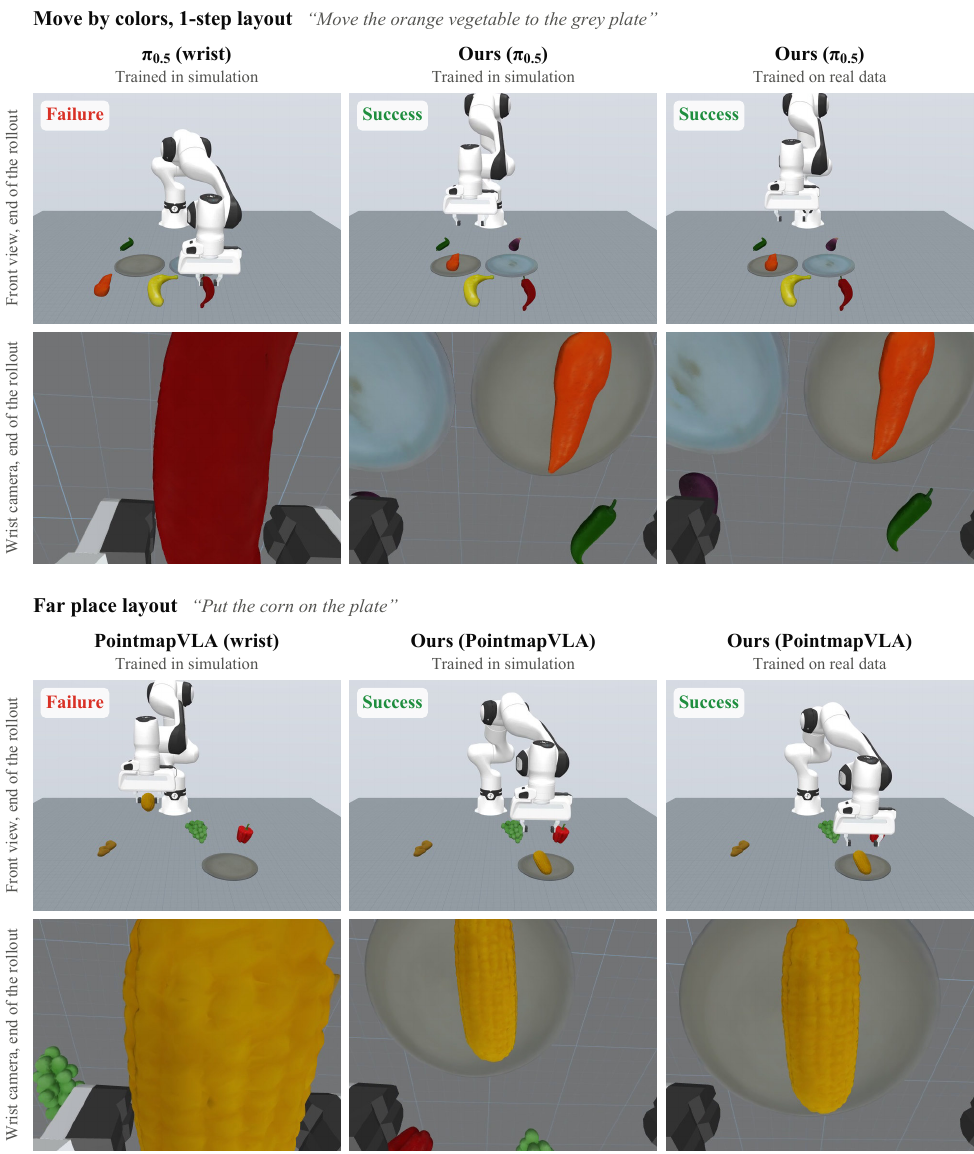}
\caption{\textbf{VegiReal2Sim in simulation.} }
\label{fig:supp_sim_rollouts}
\end{figure*}

\paragraph{Reproducible layout interface.}
\label{sec:supp_layout_ui}
To test all policies on the same layouts in both domains, we build an interface that turns a manually arranged scene into a reusable specification (see~\cref{fig:supp_layout_ui}).
The user places the objects on a metric top view and selects the instruction.
From this specification, we construct the simulated scene and obtain a setup sheet for placing the same objects on the real table.
Our evaluation set contains 30 layouts in six categories of five layouts each.
\begin{itemize}
    \item \textbf{Move by colors}: the robot places one or two of five colored vegetables on the plates of the correct colors in the instructed order.
    \item \textbf{Random place}: the target of the plate-placement task is 15--38\,cm away from the plate.
    \item \textbf{Far place}: the target of the plate-placement task is 55--59\,cm away from the plate.
    \item \textbf{Unseen sets}: the scene combines food objects that never appear together in the demonstrations.
\end{itemize}
Move by colors and Unseen sets each have a one-step and a two-step category, which gives six categories in total.
We evaluate each policy with five seeds per layout in simulation and with one trial per layout on the real robot (see~\cref{fig:supp_real_rollouts,fig:supp_sim_rollouts}).

\begin{table*}[t]
\centering
\caption{\textbf{Full evaluation results on LIBERO-RAND.} We report success rate (\%) over 5 seeds. Unchanged uses a 0\,cm floor-height change and the original camera view.
The $\pm$8\,cm result averages the $-$8 and $+$8\,cm rates within each seed. 
\textbf{Bold} and \underline{underlined} indicate the best and the second best results in each column. Policies without an external camera retain their Unchanged result at 45$^\circ$.
}
\label{tab:libero500_full}
\small
\setlength{\tabcolsep}{4pt}
\begin{tabular}{@{}llccccc@{}}
 & & \multicolumn{2}{c}{Same Env.} & \multicolumn{3}{c}{Environment Changes} \\
\cmidrule(lr){3-4}\cmidrule(l){5-7}
Input & Method & Easy & Hard & Unchanged & \makecell{Floor height\\$\pm$8\,cm} & \makecell{Ext.\ camera\\45$^\circ$} \\
\midrule
\multirow{9.4}{*}{Wrist + Ext.} & \multicolumn{6}{l}{\textit{WAM}} \\
 & Flex-$\pi$~\cite{yan2026flexpi} & 85.2\std{3.0} & 39.6\std{8.2} & 77.6\std{4.3} & 70.8\std{3.6} & 70.4\std{3.8} \\
 & ImageWAM~\cite{zhang2026imagewam} (Ovis-U1) & 89.6\std{5.2} & 44.8\std{6.4} & 85.2\std{5.0} & 40.0\std{4.4} & 48.4\std{6.1} \\
\noalign{\vskip 2pt}
\omit & \multispan6\leaders\hbox{\kern1pt\vrule width0.4pt height0.4pt\kern1pt}\hfill\cr
\noalign{\vskip 2pt}
 & \multicolumn{6}{l}{\textit{VLA}} \\
 & ABot-M0~\cite{yang2026abot} & 78.8\std{1.1} & 38.0\std{7.5} & 81.2\std{10.0} & 59.6\std{4.8} & 40.8\std{4.6} \\
 & InternVLA-A1.5~\cite{ma2026internvla} & 90.8\std{4.6} & 42.4\std{4.1} & 84.0\std{5.5} & 39.8\std{3.6} & 41.2\std{5.0} \\
 & MolmoAct2~\cite{fang2026molmoact2} & 89.2\std{3.0} & 60.0\std{4.2} & \underline{89.6}\std{7.9} & 41.6\std{2.2} & 71.2\std{5.4} \\
 & $\pi_{0.5}$~\cite{black2025pi05} & 88.4\std{5.9} & \underline{73.6}\std{8.8} & \underline{89.6}\std{1.7} & 71.0\std{2.5} & 36.0\std{4.2} \\
 & PointmapVLA~\cite{hwang2026pointmapvla} (w/ GT pointmaps) & \textbf{97.2}\std{2.3} & 70.0\std{4.2} & \underline{89.6}\std{1.7} & 83.0\std{3.4} & 88.0\std{3.5} \\
\midrule
\midrule
\multirow{3}{*}{Wrist} & MolmoAct2~\cite{fang2026molmoact2} & 45.2\std{5.0} & 9.6\std{2.2} & 52.0\std{2.4} & 26.2\std{5.0} & 52.0\std{2.4} \\
 & $\pi_{0.5}$~\cite{black2025pi05} & 58.0\std{1.4} & 6.8\std{3.9} & 57.2\std{6.3} & 50.6\std{3.2} & 57.2\std{6.3} \\
 & PointmapVLA~\cite{hwang2026pointmapvla} (w/ GT pointmaps) & 49.6\std{4.3} & 13.6\std{3.3} & 52.4\std{4.3} & 49.6\std{3.4} & 52.4\std{4.3} \\
\midrule
\multirow{6}{*}{Wrist + Memory} & MemoryVLA~\cite{shi2026memoryvla} (OpenVLA) & 49.2\std{3.6} & 5.6\std{0.9} & 34.8\std{4.1} & 28.4\std{3.3} & 34.8\std{4.1} \\
 & MME-VLA FrameSamp+Modul~\cite{dai2026robomme} ($\pi_{0.5}$) & 39.2\std{9.7} & 4.8\std{3.0} & 40.4\std{6.1} & 32.4\std{5.7} & 40.4\std{6.1} \\
 & NativeMEM~\cite{wang2026nativemem} ($\pi_{0.5}$) & 49.6\std{11.2} & 11.2\std{3.0} & 56.4\std{11.8} & 38.4\std{5.2} & 56.4\std{11.8} \\
 & SimpleMemVLA~\cite{yin2026simplememvla} (Qwen3.5-4B) & 74.0\std{4.7} & 15.6\std{2.2} & 71.2\std{11.9} & 28.0\std{2.3} & 71.2\std{11.9} \\
 & Ours ($\pi_{0.5}$) & 92.0\std{2.4} & 70.4\std{6.2} & 88.4\std{3.6} & \underline{85.0}\std{2.1} & \underline{88.4}\std{3.6} \\
 & Ours (PointmapVLA) & \underline{96.8}\std{1.1} & \textbf{85.2}\std{3.0} & \textbf{97.2}\std{1.1} & \textbf{86.2}\std{2.6} & \textbf{97.2}\std{1.1} \\
\bottomrule
\end{tabular}
\end{table*}

\setcounter{dbltopnumber}{3}
\begin{table*}[t]
\centering
\caption{\textbf{Results on full LIBERO}~\cite{liu2023libero}. We report success rate (\%) over 50 initial states per task and 3 seeds. Note that even with only the wrist camera, the success rates already reach 94\% to 98\%, and the input settings of a backbone differ by at most 2.4 points, which makes it hard to discriminate between methods on this benchmark.}
\label{tab:libero-full}
\small
\setlength{\tabcolsep}{3pt}
\begin{tabular*}{\textwidth}{@{\extracolsep{\fill}}lllccccc@{}}
\toprule
Input & Method & Source & Spatial & Object & Goal & Long & Avg. \\
\midrule
\multirow{2}{*}{Wrist + Ext.} & $\pi_{0.5}$~\cite{black2025pi05} & Published & 98.8 & 98.2 & 98.0 & 92.4 & 96.8 \\
 & PointmapVLA~\cite{hwang2026pointmapvla} & Published & 99.4 & 99.5 & 99.3 & 97.9 & 99.0 \\
\midrule
\midrule
\multirow{2}{*}{Wrist} & $\pi_{0.5}$~\cite{black2025pi05} & Our run & 97.4 & 98.3 & 96.7 & 85.4 & 94.4 \\
 & PointmapVLA~\cite{hwang2026pointmapvla} & Our run & 98.6 & 99.7 & 99.1 & 96.3 & 98.4 \\
\midrule
\multirow{2}{*}{Wrist + Memory} & Ours ($\pi_{0.5}$~\cite{black2025pi05}) & Our run & 98.2 & 99.1 & 97.1 & 87.3 & 95.4 \\
 & Ours (PointmapVLA~\cite{hwang2026pointmapvla}) & Our run & 99.4 & 99.1 & 97.6 & 96.1 & 98.1 \\
\bottomrule
\end{tabular*}
\end{table*}

\begin{table*}[t]
\begin{minipage}[t]{\columnwidth}
\vspace{0pt}
\centering
\caption{\textbf{Evaluation results on LIBERO-Plus}~\cite{fei2026liberoplus}. We report the total success rate (\%) over 10,030 variants and 3 seeds.}
\label{tab:libero-plus}
\small
\setlength{\tabcolsep}{2pt}
\begin{tabular*}{\linewidth}{@{\extracolsep{\fill}}llc@{}}
\toprule
Input & Method & Total (\%) \\
\midrule
\multirow{2}{*}{Wrist + Ext.} & $\pi_{0.5}$~\cite{black2025pi05} & 85.3 \\
 & PointmapVLA~\cite{hwang2026pointmapvla} & 92.4 \\
\midrule
\midrule
\multirow{2}{*}{Wrist} & $\pi_{0.5}$~\cite{black2025pi05} & 81.6 \\
 & PointmapVLA~\cite{hwang2026pointmapvla} & 90.7 \\
\midrule
\multirow{2}{*}{Wrist + Memory} & Ours ($\pi_{0.5}$~\cite{black2025pi05}) & 83.3 \\
 & Ours (PointmapVLA~\cite{hwang2026pointmapvla}) & 91.6 \\
\bottomrule
\end{tabular*}
\end{minipage}
\hfill%
\begin{minipage}[t]{\columnwidth}
\vspace{0pt}
\centering
\caption{\textbf{Results on RoboCasa}~\cite{nasiriany2024robocasa}. We report success rate (\%) over 24 kitchen tasks with 50 episodes each and 3 seeds.}
\label{tab:robocasa}
\small
\setlength{\tabcolsep}{3pt}
\begin{tabular*}{\linewidth}{@{\extracolsep{\fill}}llc@{}}
\toprule
Input & Method & SR (\%) \\
\midrule
\multirow{2}{*}{Wrist + Ext.} & $\pi_{0.5}$~\cite{black2025pi05} & 56.3 \\
 & PointmapVLA~\cite{hwang2026pointmapvla} & 77.8 \\
\midrule
\midrule
\multirow{2}{*}{Wrist} & $\pi_{0.5}$~\cite{black2025pi05} & 44.3 \\
 & PointmapVLA~\cite{hwang2026pointmapvla} & 66.8 \\
\midrule
\multirow{2}{*}{Wrist + Memory} & Ours ($\pi_{0.5}$~\cite{black2025pi05}) & 50.6 \\
 & Ours (PointmapVLA~\cite{hwang2026pointmapvla}) & 70.5 \\
\bottomrule
\end{tabular*}
\end{minipage}

\end{table*}

\begin{table*}[t]
\centering
\caption{\textbf{VegiReal2Sim results by layout category.} We design six categories of layouts for our real-robot and simulation tests, containing both in-distribution and unseen layouts. We report the number of successful rollouts in each category and the overall success rate. \textbf{Bold} indicates the best result among the policies trained and tested in the same domain. }
\label{tab:supp_vegireal_categories}
\small
\setlength{\tabcolsep}{6pt}
\begin{tabular}{@{}llccccccc@{}}
\toprule
 & & \multicolumn{4}{c}{One-step instructions} & \multicolumn{2}{c}{Two-step instructions} & \\
\cmidrule(lr){3-6}\cmidrule(lr){7-8}
Backbone & Method & Move by colors & Random place & Far place & Unseen sets & Move by colors & Unseen sets & All (\%) \\
\midrule
\multicolumn{9}{c}{\textbf{Trained and tested in simulation} (successes out of 25 rollouts per category)} \\
\midrule
\multirow{2}{*}{$\pi_{0.5}$} & Wrist & 15 & \textbf{23} & 15 & 0 & 8 & 1 & 41.3 \\
 & Ours & \textbf{20} & 18 & \textbf{21} & 7 & \textbf{25} & 9 & 66.7 \\
\addlinespace[3pt]
\multirow{2}{*}{PointmapVLA} & Wrist & 15 & 19 & 19 & \textbf{11} & 8 & 4 & 50.7 \\
 & Ours & \textbf{20} & 20 & 18 & 5 & 24 & \textbf{19} & \textbf{70.7} \\
\midrule
\multicolumn{9}{c}{\textbf{Trained and tested on the real robot} (successes out of 5 trials per category)} \\
\midrule
\multirow{2}{*}{$\pi_{0.5}$} & Wrist & 3 & \textbf{5} & 4 & 4 & 1 & 0 & 56.7 \\
 & Ours & \textbf{5} & \textbf{5} & \textbf{5} & \textbf{5} & 4 & 4 & 93.3 \\
\addlinespace[3pt]
PointmapVLA & Ours & \textbf{5} & \textbf{5} & 4 & \textbf{5} & \textbf{5} & \textbf{5} & \textbf{96.7} \\
\midrule
\multicolumn{9}{c}{\textbf{Trained on real data, tested in simulation} (successes out of 25 rollouts per category)} \\
\midrule
$\pi_{0.5}$ & Ours & 18 & 15 & 19 & 6 & 6 & 1 & 43.3 \\
PointmapVLA & Ours & 25 & 20 & 10 & 14 & 21 & 12 & 68.0 \\
\midrule
\multicolumn{9}{c}{\textbf{Trained in simulation, tested on the real robot} (successes out of 5 trials per category)} \\
\midrule
$\pi_{0.5}$ & Ours & 4 & 5 & 5 & 4 & 0 & 0 & 60.0 \\
PointmapVLA & Ours & 4 & 4 & 1 & 4 & 2 & 3 & 60.0 \\
\bottomrule
\end{tabular}
\end{table*}

\section{More Experimental Results}
\label{sec:supp_results}

\subsection{Full LIBERO-RAND Results}
\label{sec:supp_libero500_full}
\begin{figure*}[p]
\centering
\rotatebox{90}{\begin{minipage}{0.98\textheight}
\centering
\includegraphics[width=\linewidth,height=0.905\textwidth,keepaspectratio]{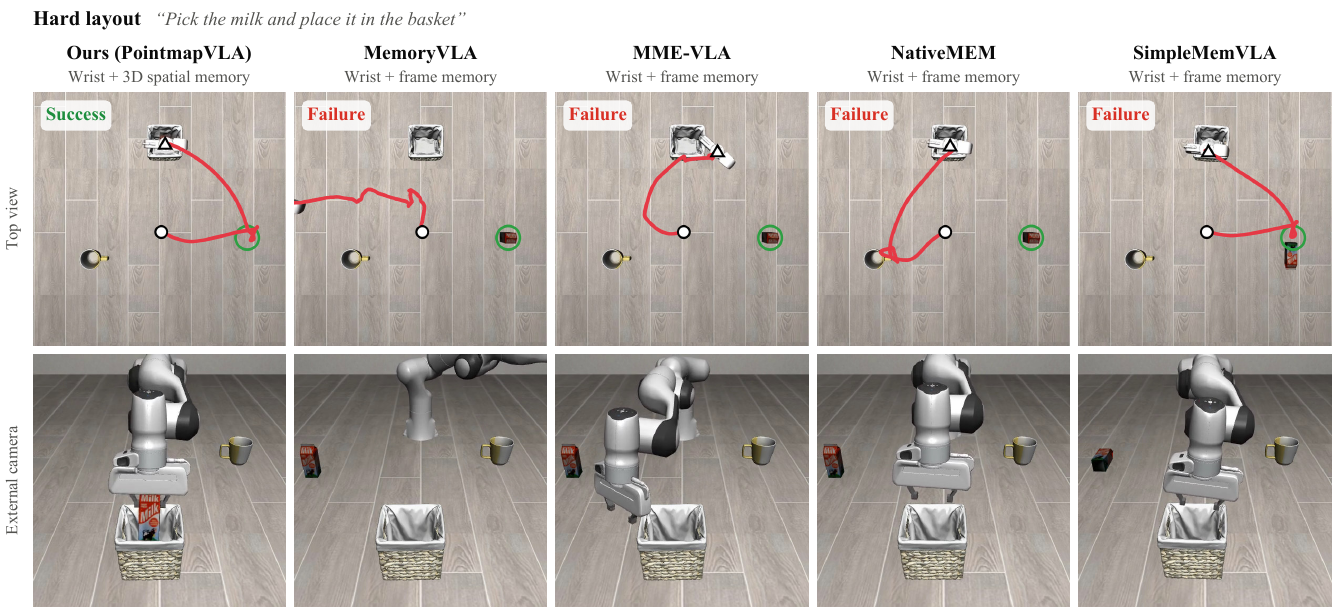}
\caption{\textbf{3D spatial memory vs.\ frame memory on LIBERO-RAND.} }
\label{fig:supp_compare_libero}
\end{minipage}}
\end{figure*}

\begin{figure*}[p]
\centering
\includegraphics[width=\linewidth,height=0.90\textheight,keepaspectratio]{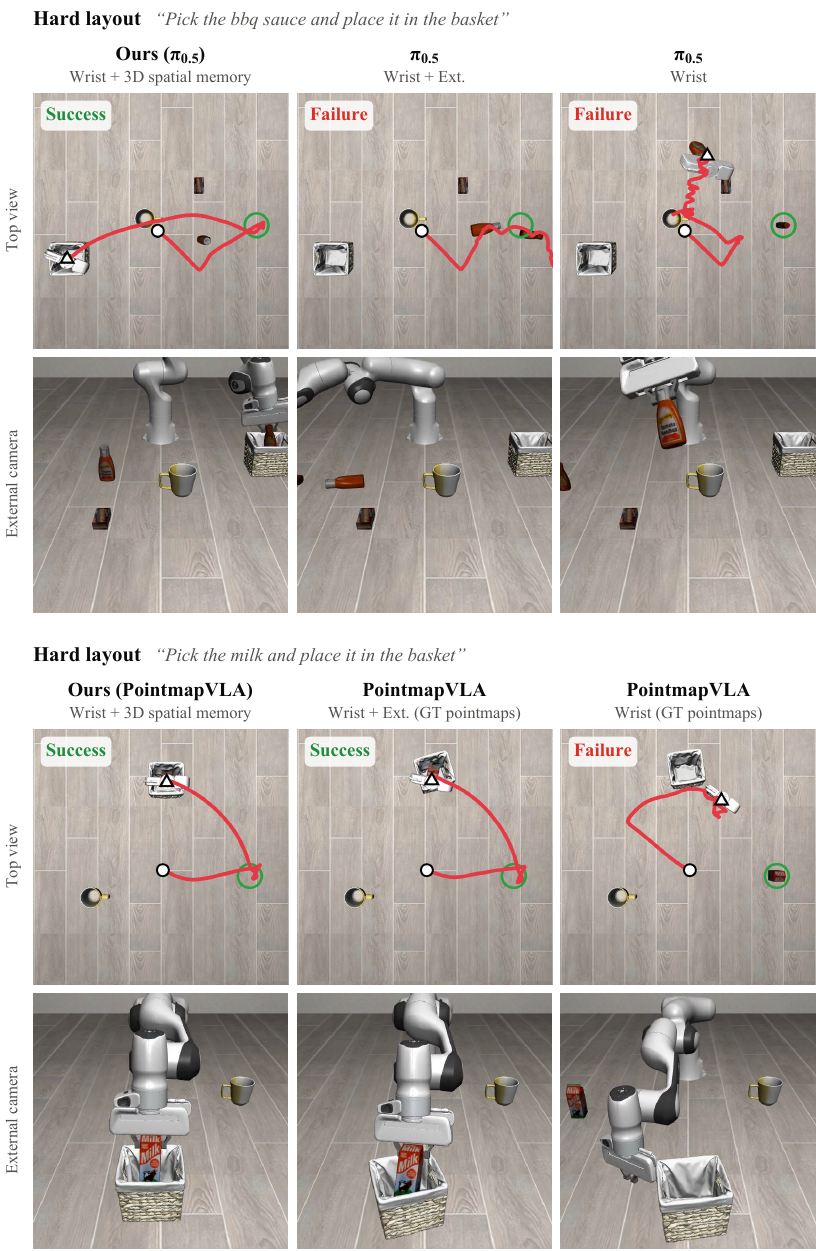}
\caption{\textbf{Same backbone with different camera inputs on LIBERO-RAND.} }
\label{fig:supp_compare_backbone}
\end{figure*}

\Cref{tab:libero500_full} extends~\cref{tab:libero500} with additional generalist policies~\cite{yang2026abot,yan2026flexpi,zhang2026imagewam,ma2026internvla,fang2026molmoact2} as a benchmark reference.
We evaluate every policy on the same 50 layouts of each split with 5 random seeds, and report the mean and standard deviation of the success rate.
Most generalist policies with an external camera drop substantially when the floor height or the camera view changes, \eg, InternVLA-A1.5 from 84.0\% to 39.8\% and 41.2\%, which supports our motivation to rely on the wrist camera only.
\Cref{fig:supp_compare_libero,fig:supp_compare_backbone} show qualitative comparisons with the frame-memory baselines and with other camera inputs of the same backbone.

\subsection{Results on Standard Benchmarks}
\label{sec:supp_standard}

\paragraph{LIBERO and LIBERO-Plus.}
We fine-tune the wrist-only baselines and our memory models on the standard LIBERO~\cite{liu2023libero} as a reference. 
As shown in~\cref{tab:libero-full}, even the wrist view alone already solves the nearly fixed layouts on standard LIBERO.
This supports our argument in~\cref{sec:supp_libero_layouts} that the performance is saturated and the differences are too small to compare the methods.
We also test the same models on LIBERO-Plus~\cite{fei2026liberoplus} without further fine-tuning.
On LIBERO-Plus (\cref{tab:libero-plus}), our memory improves both wrist-only baselines and brings them close to the policies with an external camera.

\paragraph{RoboCasa.}
We fine-tune on the MG-300 demonstrations of 24 kitchen tasks~\cite{nasiriany2024robocasa}.
As shown in~\cref{tab:robocasa}, our memory improves both wrist-only baselines and narrows the gap to the policies with one or two external cameras, while our policies only need the wrist camera for inference.

\subsection{VegiReal2Sim Results by Layout Category}
\label{sec:supp_vegireal_categories}
\begin{figure*}[p]
\centering
\includegraphics[width=\linewidth,height=0.90\textheight,keepaspectratio]{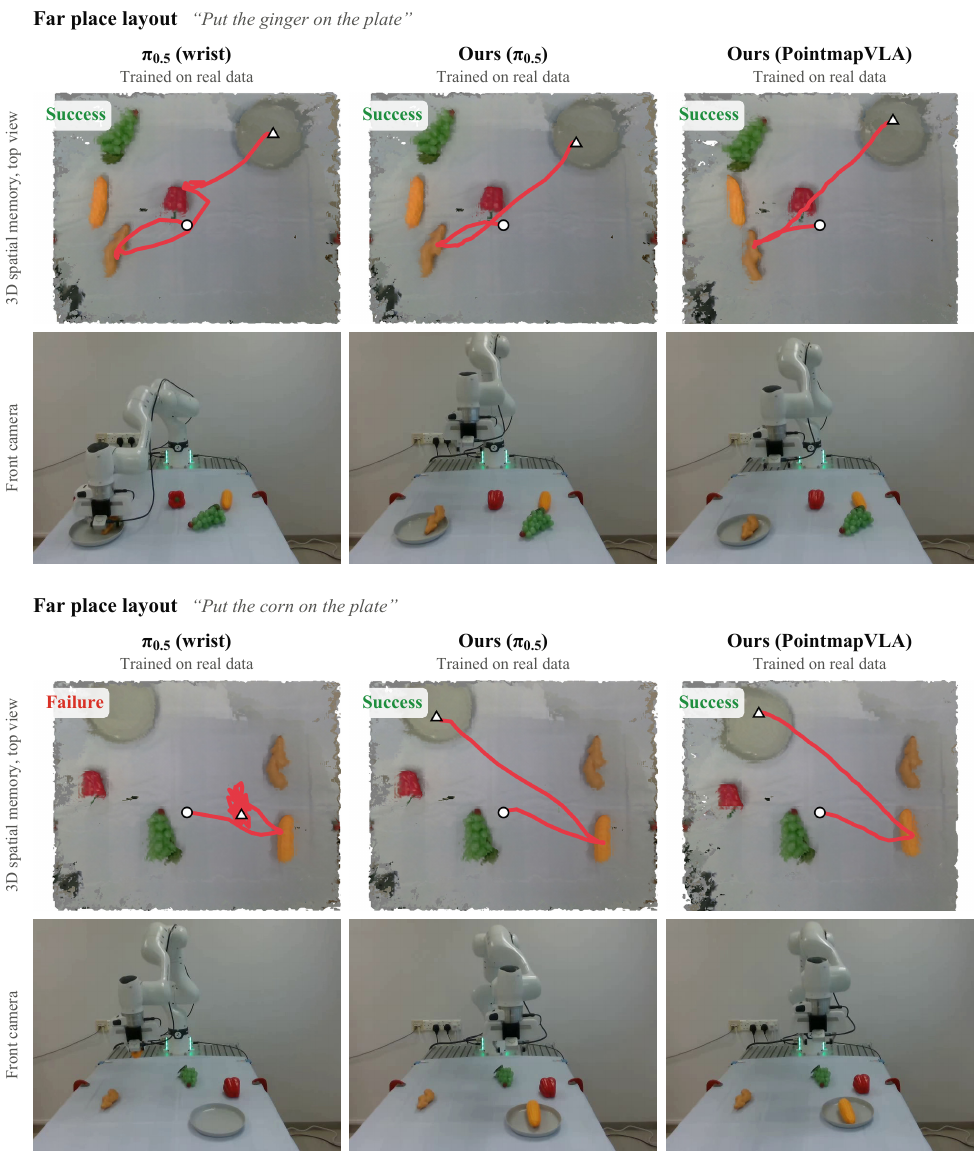}
\caption{\textbf{VegiReal2Sim on the real robot.} }
\label{fig:supp_real_rollouts}
\end{figure*}

\Cref{tab:supp_vegireal_categories} breaks down the results of~\cref{tab:closedloop} into the six layout categories of~\cref{sec:supp_layout_ui}.
Each category has 25 rollouts in simulation (five layouts with five seeds) and five trials on the real robot.
The wrist-only baselines perform well when the target is close to the plate (Random place), but they fail in most of the two-step tasks.
We believe that this is because the wrist camera is close to the plate after the first placement and no longer sees the other objects.
Our memory keeps the whole scene available to the policy, and therefore brings the largest gains on these longer-horizon tasks, both in simulation and on the real robot.
It also helps $\pi_{0.5}$ when the target is far from the plate (Far place).
Even when the wrist-only baseline succeeds on these layouts, it takes a detour to find the plate, whereas our policies move to the plate on a smoother and more direct path (see~\cref{fig:supp_real_rollouts}).

\section*{LLM Usage Statement}

We used Codex (OpenAI) and Claude Code (Anthropic) during the research and preparation of this manuscript.
Their use included helping with drafting and revising text, editing and grammar, plotting, figure formatting.
The manuscript has been fully reviewed and rewritten in the authors' own words.
In large-scale experiments, LLMs are used for data processing, batch execution, and analysis of recorded execution logs.
The results are fully reviewed and confirmed by the authors before being compiled into the paper.
The authors are responsible for the final content and reported results.

{
    \small
    \bibliographystyle{ieeenat_fullname}
    \bibliography{main}
}
\clearpage
\clearpage

\begin{table*}[t]
\centering
\caption{\textbf{Full floor-height evaluation on LIBERO-RAND.} We report success rate (\%) over 5 seeds on the 50 robustness layouts, with the delta from Unchanged in percentage points below. \textbf{Bold}: best; \underline{underlined}: second best.}
\label{tab:supp_floor_height}
\small
\setlength{\tabcolsep}{1.5pt}
\newcommand{\sweepdelta}[2][gray]{{\scriptsize\color{#1}#2}}
\begin{tabular*}{\textwidth}{@{\extracolsep{\fill}}ll*{7}{c}@{}}
 & & \multicolumn{7}{c}{Floor height change (cm)} \\
\cmidrule(l){3-9}
Input & Method & $-$12 & $-$8 & $-$4 & \makecell{Unchanged\\(0)} & $+$4 & $+$8 & $+$12 \\
\midrule
\multirow{14}{*}{Wrist + Ext.} & \multirow{2}{*}{ABot-M0~\cite{yang2026abot}} & 58.0\std{3.7} & 65.2\std{5.6} & 74.4\std{2.6} & 81.2\std{10.0} & 68.4\std{6.2} & 54.0\std{4.5} & 26.8\std{6.7} \\
 & & \sweepdelta[BrickRed]{$-23.2$} & \sweepdelta[BrickRed]{$-16.0$} & \sweepdelta[BrickRed]{$-6.8$} & \sweepdelta{---} & \sweepdelta[BrickRed]{$-12.8$} & \sweepdelta[BrickRed]{$-27.2$} & \sweepdelta[BrickRed]{$-54.4$} \\
 & \multirow{2}{*}{Flex-$\pi$~\cite{yan2026flexpi}} & \underline{74.8}\std{4.8} & 76.0\std{5.5} & 78.8\std{3.0} & 77.6\std{4.3} & 82.8\std{4.6} & 65.6\std{2.2} & 42.8\std{2.7} \\
 & & \sweepdelta[BrickRed]{$-2.8$} & \sweepdelta[BrickRed]{$-1.6$} & \sweepdelta[RoyalBlue]{$+1.2$} & \sweepdelta{---} & \sweepdelta[RoyalBlue]{$+5.2$} & \sweepdelta[BrickRed]{$-12.0$} & \sweepdelta[BrickRed]{$-34.8$} \\
 & \multirow{2}{*}{ImageWAM~\cite{zhang2026imagewam} (Ovis-U1)} & 30.4\std{3.3} & 49.2\std{6.4} & 72.0\std{6.5} & 85.2\std{5.0} & 76.4\std{7.0} & 30.8\std{3.0} & 14.0\std{3.7} \\
 & & \sweepdelta[BrickRed]{$-54.8$} & \sweepdelta[BrickRed]{$-36.0$} & \sweepdelta[BrickRed]{$-13.2$} & \sweepdelta{---} & \sweepdelta[BrickRed]{$-8.8$} & \sweepdelta[BrickRed]{$-54.4$} & \sweepdelta[BrickRed]{$-71.2$} \\
 & \multirow{2}{*}{InternVLA-A1.5~\cite{ma2026internvla}} & 18.4\std{3.8} & 36.0\std{5.1} & 72.0\std{2.0} & 84.0\std{5.5} & 75.2\std{5.4} & 43.6\std{7.1} & 5.6\std{4.8} \\
 & & \sweepdelta[BrickRed]{$-65.6$} & \sweepdelta[BrickRed]{$-48.0$} & \sweepdelta[BrickRed]{$-12.0$} & \sweepdelta{---} & \sweepdelta[BrickRed]{$-8.8$} & \sweepdelta[BrickRed]{$-40.4$} & \sweepdelta[BrickRed]{$-78.4$} \\
 & \multirow{2}{*}{MolmoAct2~\cite{fang2026molmoact2}} & 11.2\std{3.3} & 26.4\std{3.3} & 60.4\std{5.4} & \underline{89.6}\std{7.9} & 85.6\std{5.2} & 56.8\std{3.6} & 26.4\std{5.2} \\
 & & \sweepdelta[BrickRed]{$-78.4$} & \sweepdelta[BrickRed]{$-63.2$} & \sweepdelta[BrickRed]{$-29.2$} & \sweepdelta{---} & \sweepdelta[BrickRed]{$-4.0$} & \sweepdelta[BrickRed]{$-32.8$} & \sweepdelta[BrickRed]{$-63.2$} \\
 & \multirow{2}{*}{$\pi_{0.5}$~\cite{black2025pi05}} & 64.8\std{7.8} & 77.6\std{1.7} & 81.2\std{3.0} & \underline{89.6}\std{1.7} & 86.8\std{3.3} & 64.4\std{4.6} & 44.4\std{4.8} \\
 & & \sweepdelta[BrickRed]{$-24.8$} & \sweepdelta[BrickRed]{$-12.0$} & \sweepdelta[BrickRed]{$-8.4$} & \sweepdelta{---} & \sweepdelta[BrickRed]{$-2.8$} & \sweepdelta[BrickRed]{$-25.2$} & \sweepdelta[BrickRed]{$-45.2$} \\
 & \multirow{2}{*}{PointmapVLA~\cite{hwang2026pointmapvla} (w/ GT pointmaps)} & 68.0\std{4.9} & 75.6\std{3.0} & \underline{84.0}\std{4.7} & \underline{89.6}\std{1.7} & 95.2\std{1.1} & \underline{90.4}\std{4.1} & \textbf{83.2}\std{5.2} \\
 & & \sweepdelta[BrickRed]{$-21.6$} & \sweepdelta[BrickRed]{$-14.0$} & \sweepdelta[BrickRed]{$-5.6$} & \sweepdelta{---} & \sweepdelta[RoyalBlue]{$+5.6$} & \sweepdelta[RoyalBlue]{$+0.8$} & \sweepdelta[BrickRed]{$-6.4$} \\
\midrule
\midrule
\multirow{6}{*}{Wrist} & \multirow{2}{*}{MolmoAct2~\cite{fang2026molmoact2}} & 16.4\std{5.2} & 32.0\std{8.1} & 49.6\std{3.3} & 52.0\std{2.4} & 40.4\std{10.1} & 20.4\std{2.6} & 7.2\std{1.8} \\
 & & \sweepdelta[BrickRed]{$-35.6$} & \sweepdelta[BrickRed]{$-20.0$} & \sweepdelta[BrickRed]{$-2.4$} & \sweepdelta{---} & \sweepdelta[BrickRed]{$-11.6$} & \sweepdelta[BrickRed]{$-31.6$} & \sweepdelta[BrickRed]{$-44.8$} \\
 & \multirow{2}{*}{$\pi_{0.5}$~\cite{black2025pi05}} & 64.0\std{6.3} & 66.0\std{8.1} & 62.4\std{7.9} & 57.2\std{6.3} & 48.8\std{4.1} & 35.2\std{1.8} & 28.8\std{3.6} \\
 & & \sweepdelta[RoyalBlue]{$+6.8$} & \sweepdelta[RoyalBlue]{$+8.8$} & \sweepdelta[RoyalBlue]{$+5.2$} & \sweepdelta{---} & \sweepdelta[BrickRed]{$-8.4$} & \sweepdelta[BrickRed]{$-22.0$} & \sweepdelta[BrickRed]{$-28.4$} \\
 & \multirow{2}{*}{PointmapVLA~\cite{hwang2026pointmapvla} (w/ GT pointmaps)} & 69.6\std{10.7} & 70.4\std{5.9} & 60.0\std{4.7} & 52.4\std{4.3} & 38.8\std{6.6} & 28.8\std{5.0} & 15.6\std{3.6} \\
 & & \sweepdelta[RoyalBlue]{$+17.2$} & \sweepdelta[RoyalBlue]{$+18.0$} & \sweepdelta[RoyalBlue]{$+7.6$} & \sweepdelta{---} & \sweepdelta[BrickRed]{$-13.6$} & \sweepdelta[BrickRed]{$-23.6$} & \sweepdelta[BrickRed]{$-36.8$} \\
\midrule
\multirow{10}{*}{Wrist + Memory} & \multirow{2}{*}{MemoryVLA~\cite{shi2026memoryvla} (OpenVLA)} & 44.4\std{6.2} & 43.2\std{4.6} & 39.2\std{5.4} & 34.8\std{4.1} & 22.0\std{1.4} & 13.6\std{2.6} & 16.0\std{4.2} \\
 & & \sweepdelta[RoyalBlue]{$+9.6$} & \sweepdelta[RoyalBlue]{$+8.4$} & \sweepdelta[RoyalBlue]{$+4.4$} & \sweepdelta{---} & \sweepdelta[BrickRed]{$-12.8$} & \sweepdelta[BrickRed]{$-21.2$} & \sweepdelta[BrickRed]{$-18.8$} \\
 & \multirow{2}{*}{MME-VLA FrameSamp+Modul~\cite{dai2026robomme} ($\pi_{0.5}$)} & 41.6\std{13.8} & 44.4\std{12.3} & 47.6\std{5.2} & 40.4\std{6.1} & 30.8\std{6.3} & 20.4\std{4.6} & 16.8\std{8.1} \\
 & & \sweepdelta[RoyalBlue]{$+1.2$} & \sweepdelta[RoyalBlue]{$+4.0$} & \sweepdelta[RoyalBlue]{$+7.2$} & \sweepdelta{---} & \sweepdelta[BrickRed]{$-9.6$} & \sweepdelta[BrickRed]{$-20.0$} & \sweepdelta[BrickRed]{$-23.6$} \\
 & \multirow{2}{*}{NativeMEM~\cite{wang2026nativemem} ($\pi_{0.5}$)} & 31.2\std{6.1} & 46.4\std{5.0} & 63.6\std{7.4} & 56.4\std{11.8} & 48.0\std{13.9} & 30.4\std{8.2} & 12.8\std{3.9} \\
 & & \sweepdelta[BrickRed]{$-25.2$} & \sweepdelta[BrickRed]{$-10.0$} & \sweepdelta[RoyalBlue]{$+7.2$} & \sweepdelta{---} & \sweepdelta[BrickRed]{$-8.4$} & \sweepdelta[BrickRed]{$-26.0$} & \sweepdelta[BrickRed]{$-43.6$} \\
 & \multirow{2}{*}{Ours ($\pi_{0.5}$)} & 65.2\std{8.8} & \underline{78.8}\std{1.8} & 78.4\std{7.0} & 88.4\std{3.6} & \underline{96.4}\std{3.6} & \textbf{91.2}\std{5.2} & 73.6\std{4.6} \\
 & & \sweepdelta[BrickRed]{$-23.2$} & \sweepdelta[BrickRed]{$-9.6$} & \sweepdelta[BrickRed]{$-10.0$} & \sweepdelta{---} & \sweepdelta[RoyalBlue]{$+8.0$} & \sweepdelta[RoyalBlue]{$+2.8$} & \sweepdelta[BrickRed]{$-14.8$} \\
 & \multirow{2}{*}{Ours (PointmapVLA)} & \textbf{84.4}\std{4.1} & \textbf{86.8}\std{3.0} & \textbf{86.4}\std{2.2} & \textbf{97.2}\std{1.1} & \textbf{96.8}\std{1.8} & 85.6\std{5.0} & \underline{78.8}\std{7.4} \\
 & & \sweepdelta[BrickRed]{$-12.8$} & \sweepdelta[BrickRed]{$-10.4$} & \sweepdelta[BrickRed]{$-10.8$} & \sweepdelta{---} & \sweepdelta[BrickRed]{$-0.4$} & \sweepdelta[BrickRed]{$-11.6$} & \sweepdelta[BrickRed]{$-18.4$} \\
\bottomrule
\end{tabular*}
\end{table*}

\begin{table*}[t]
\centering
\caption{\textbf{External-camera rotation on LIBERO-RAND.} We report success rate (\%) over 5 seeds on the 50 layouts for all methods with an external camera, with the delta from 0$^\circ$ in percentage points below. \textbf{Bold}: best; \underline{underlined}: second best.}
\label{tab:supp_camera_sweep}
\small
\setlength{\tabcolsep}{2pt}
\newcommand{\sweepdelta}[2][gray]{{\scriptsize\color{#1}#2}}
\begin{tabular*}{\textwidth}{@{\extracolsep{\fill}}l*{7}{c}@{}}
 & \multicolumn{7}{c}{External-camera rotation (degrees)} \\
\cmidrule(l){2-8}
Method & \makecell{Unchanged\\(0)} & 15 & 30 & 45 & 60 & 75 & 90 \\
\midrule
\multicolumn{8}{l}{\textit{WAM}} \\
\multirow{2}{*}{Flex-$\pi$~\cite{yan2026flexpi}} & 85.2\std{3.0} & 72.0\std{5.5} & 59.6\std{2.6} & 57.2\std{3.9} & \underline{48.4}\std{5.0} & \underline{35.6}\std{3.6} & \underline{22.8}\std{3.6} \\
 & \sweepdelta{---} & \sweepdelta[BrickRed]{$-13.2$} & \sweepdelta[BrickRed]{$-25.6$} & \sweepdelta[BrickRed]{$-28.0$} & \sweepdelta[BrickRed]{$-36.8$} & \sweepdelta[BrickRed]{$-49.6$} & \sweepdelta[BrickRed]{$-62.4$} \\
\multirow{2}{*}{ImageWAM~\cite{zhang2026imagewam} (Ovis-U1)} & 89.6\std{5.2} & \underline{86.4}\std{4.3} & 54.0\std{6.3} & 37.2\std{3.6} & 21.6\std{3.0} & 16.0\std{2.0} & 10.8\std{2.3} \\
 & \sweepdelta{---} & \sweepdelta[BrickRed]{$-3.2$} & \sweepdelta[BrickRed]{$-35.6$} & \sweepdelta[BrickRed]{$-52.4$} & \sweepdelta[BrickRed]{$-68.0$} & \sweepdelta[BrickRed]{$-73.6$} & \sweepdelta[BrickRed]{$-78.8$} \\
\noalign{\vskip 2pt}
\multispan8\leaders\hbox{\kern1pt\vrule width0.4pt height0.4pt\kern1pt}\hfill\cr
\noalign{\vskip 2pt}
\multicolumn{8}{l}{\textit{VLA}} \\
\multirow{2}{*}{ABot-M0~\cite{yang2026abot}} & 78.8\std{1.1} & 60.8\std{5.9} & 52.8\std{4.6} & 30.0\std{3.2} & 14.0\std{2.0} & 7.2\std{3.0} & 5.2\std{1.1} \\
 & \sweepdelta{---} & \sweepdelta[BrickRed]{$-18.0$} & \sweepdelta[BrickRed]{$-26.0$} & \sweepdelta[BrickRed]{$-48.8$} & \sweepdelta[BrickRed]{$-64.8$} & \sweepdelta[BrickRed]{$-71.6$} & \sweepdelta[BrickRed]{$-73.6$} \\
\multirow{2}{*}{InternVLA-A1.5~\cite{ma2026internvla}} & \underline{90.8}\std{4.6} & 71.6\std{2.6} & 52.0\std{2.0} & 32.8\std{6.1} & 17.6\std{2.2} & 4.4\std{3.6} & 1.6\std{0.9} \\
 & \sweepdelta{---} & \sweepdelta[BrickRed]{$-19.2$} & \sweepdelta[BrickRed]{$-38.8$} & \sweepdelta[BrickRed]{$-58.0$} & \sweepdelta[BrickRed]{$-73.2$} & \sweepdelta[BrickRed]{$-86.4$} & \sweepdelta[BrickRed]{$-89.2$} \\
\multirow{2}{*}{MolmoAct2~\cite{fang2026molmoact2}} & 89.2\std{3.0} & 84.8\std{4.1} & \underline{73.6}\std{5.2} & \underline{66.4}\std{3.0} & 48.0\std{2.8} & 29.6\std{3.0} & 8.8\std{2.3} \\
 & \sweepdelta{---} & \sweepdelta[BrickRed]{$-4.4$} & \sweepdelta[BrickRed]{$-15.6$} & \sweepdelta[BrickRed]{$-22.8$} & \sweepdelta[BrickRed]{$-41.2$} & \sweepdelta[BrickRed]{$-59.6$} & \sweepdelta[BrickRed]{$-80.4$} \\
\multirow{2}{*}{$\pi_{0.5}$~\cite{black2025pi05}} & 88.4\std{5.9} & 76.8\std{4.8} & 50.8\std{3.0} & 24.8\std{4.1} & 5.6\std{0.9} & 0.0\std{0.0} & 0.8\std{1.1} \\
 & \sweepdelta{---} & \sweepdelta[BrickRed]{$-11.6$} & \sweepdelta[BrickRed]{$-37.6$} & \sweepdelta[BrickRed]{$-63.6$} & \sweepdelta[BrickRed]{$-82.8$} & \sweepdelta[BrickRed]{$-88.4$} & \sweepdelta[BrickRed]{$-87.6$} \\
\multirow{2}{*}{PointmapVLA~\cite{hwang2026pointmapvla} (w/ GT pointmaps)} & \textbf{97.2}\std{2.3} & \textbf{88.4}\std{3.3} & \textbf{85.2}\std{1.8} & \textbf{80.4}\std{3.6} & \textbf{84.0}\std{2.8} & \textbf{86.4}\std{1.7} & \textbf{86.0}\std{1.4} \\
 & \sweepdelta{---} & \sweepdelta[BrickRed]{$-8.8$} & \sweepdelta[BrickRed]{$-12.0$} & \sweepdelta[BrickRed]{$-16.8$} & \sweepdelta[BrickRed]{$-13.2$} & \sweepdelta[BrickRed]{$-10.8$} & \sweepdelta[BrickRed]{$-11.2$} \\
\bottomrule
\end{tabular*}
\end{table*}

\clearpage

\clearpage

\clearpage

\clearpage

\clearpage

\begin{figure*}[p]
\centering
\rotatebox{90}{\begin{minipage}{0.98\textheight}
\centering
\includegraphics[width=\linewidth,height=0.905\textwidth,keepaspectratio]{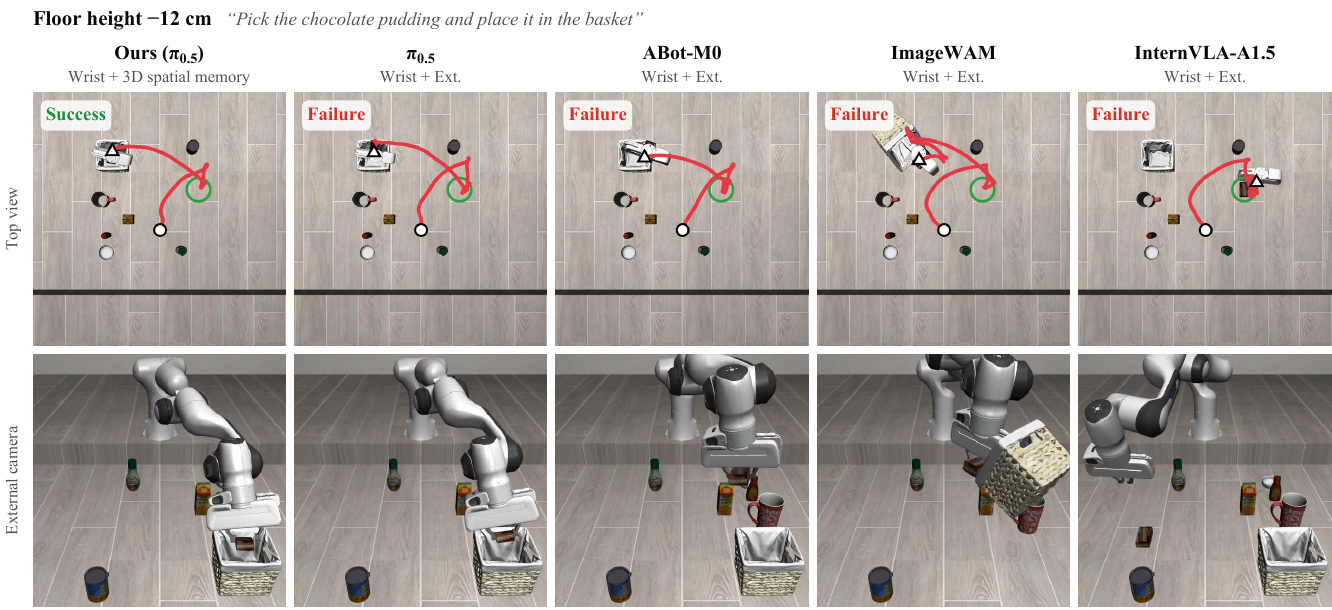}
\caption{\textbf{Floor height lowered by 12\,cm on LIBERO-RAND.} }
\label{fig:supp_compare_floor}
\end{minipage}}
\end{figure*}
\clearpage

\begin{figure*}[p]
\centering
\rotatebox{90}{\begin{minipage}{0.98\textheight}
\centering
\includegraphics[width=\linewidth,height=0.905\textwidth,keepaspectratio]{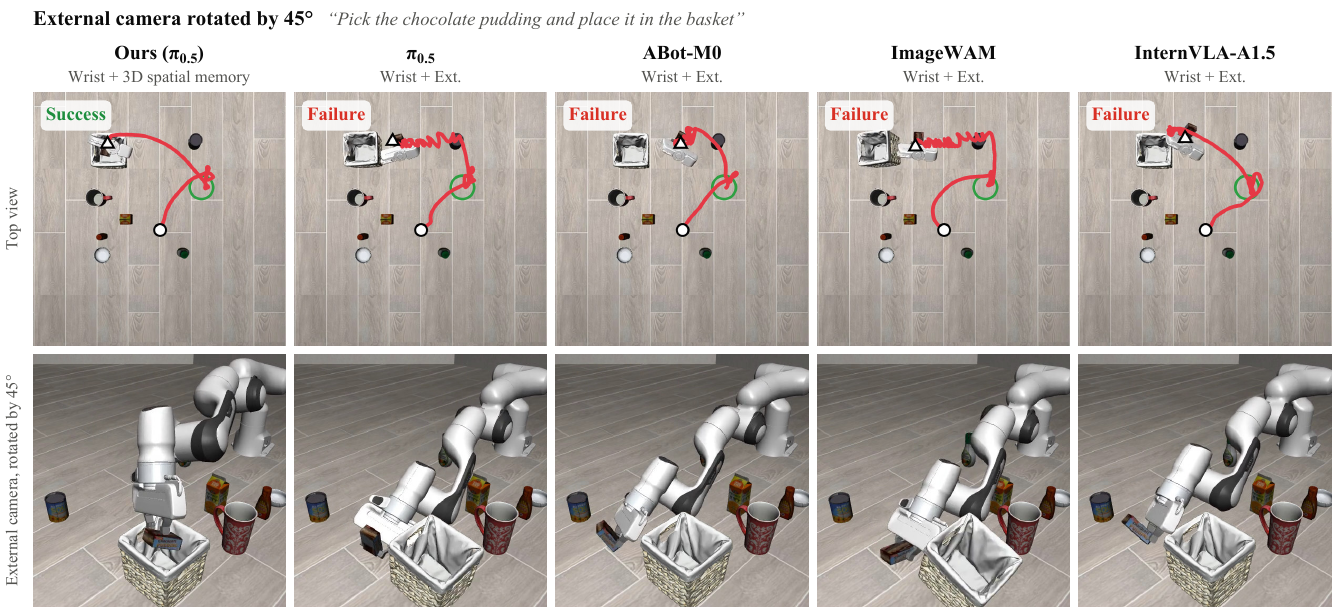}
\caption{\textbf{External camera rotated by 45$^\circ$ on LIBERO-RAND.} }
\label{fig:supp_compare_camera}
\end{minipage}}
\end{figure*}
\clearpage

\clearpage

\clearpage

\clearpage

\end{document}